\documentclass{article}
\usepackage{iclr2027_conference,times}

\usepackage[utf8]{inputenc} 
\usepackage[T1]{fontenc}    
\usepackage[table,dvipsnames]{xcolor}
\usepackage[misc]{ifsym}
\usepackage{wrapfig}
\usepackage{needspace}
\usepackage[colorlinks=true, linkcolor=blue, citecolor=blue, urlcolor=blue]{hyperref}
\usepackage{xurl}
\usepackage{url}
\usepackage{booktabs}
\usepackage{graphicx}
\usepackage{multirow}
\usepackage{dsfont}
\usepackage{arydshln}
\usepackage{enumitem}
\usepackage{amsmath}
\usepackage{amssymb}
\usepackage{caption}
\usepackage{subcaption}
\usepackage{tabularx}
\usepackage{colortbl}
\usepackage{tikz}
\usetikzlibrary{positioning, shapes.geometric}
\usepackage{fvextra}
\usepackage{dashrule}
\usepackage{algorithm}
\usepackage{algpseudocode}
\usepackage{comment}
\usepackage{nicefrac}
\usepackage{microtype}
\usepackage{array}
\usepackage{makecell}
\usepackage{newunicodechar}
\usepackage{pifont}
\usepackage{xspace}
\usepackage[most]{tcolorbox}

\newunicodechar{✓}{\ding{51}}
\newunicodechar{✗}{\ding{55}}

\newtcolorbox{casebox}[2]{breakable, enhanced, colback=#2, colframe=#1,
  boxrule=1pt, arc=6pt, left=5pt, right=5pt, top=4pt, bottom=4pt,
  before skip=10pt, after skip=12pt}

\newcommand{\ourmodel}{\textup{daVinci-Searcher}\xspace}
\newcommand{\citedmodel}[2]{\textbf{#1}~{\scriptsize\citep{#2}}}

\newcommand{\mainbenchmarkheader}[1]{%
  \sbox0{\textbf{#1}}%
  \ifdim\wd0>\linewidth
    \resizebox{\linewidth}{!}{\usebox0}%
  \else
    \usebox0%
  \fi
}

\definecolor{boxfill}{rgb}{0.95,0.97,1.0}
\definecolor{boxstroke}{rgb}{0.2,0.4,0.7}
\definecolor{panelblue}{rgb}{0.86,0.95,0.99}
\definecolor{grpA}{RGB}{255,235,220}
\definecolor{grpB}{RGB}{235,255,235}
\definecolor{grpC}{RGB}{250,235,240}
\definecolor{grpD}{RGB}{255,250,228}
\definecolor{grpE}{RGB}{228,248,246}
\definecolor{grpF}{RGB}{244,234,252}
\definecolor{chunkcolor}{rgb}{0.78,0.15,0.12}
\definecolor{goodfill}{RGB}{230,245,232}
\definecolor{goodstroke}{RGB}{70,150,85}
\definecolor{badfill}{RGB}{252,231,236}
\definecolor{badstroke}{RGB}{198,80,105}
\newtcolorbox{pseudocodebox}[1]{
  enhanced,
  breakable,
  title={#1},
  colback=gray!10,
  colframe=gray!80!black,
  colbacktitle=gray!80!black,
  coltitle=white,
  fonttitle=\bfseries,
  fontupper=\small,
  boxrule=0.8pt,
  arc=3pt,
  left=5pt,
  right=5pt,
  top=4pt,
  bottom=4pt,
  toptitle=3pt,
  bottomtitle=3pt,
  before skip=10pt,
  after skip=10pt
}
\newtcblisting{promptbox}[1]{
  enhanced,
  breakable,
  listing only,
  listing engine=listings,
  title={#1},
  colback=gray!10,
  colframe=gray!80!black,
  colbacktitle=gray!80!black,
  coltitle=white,
  fonttitle=\bfseries,
  boxrule=0.8pt,
  arc=3pt,
  left=4pt,
  right=4pt,
  top=4pt,
  bottom=4pt,
  toptitle=3pt,
  bottomtitle=3pt,
  before skip=8pt,
  after skip=12pt,
  listing options={
    basicstyle=\ttfamily\fontsize{7.2pt}{8.6pt}\selectfont,
    breaklines=true,
    breakatwhitespace=false,
    columns=fullflexible,
    keepspaces=true,
    showstringspaces=false,
    upquote=true,
    escapeinside={(*@}{@*)}
  }
}

\title{\ourmodel: Eliciting Deep Research\\Capabilities Data Efficiently}

\author{%
  {\small
    Yikun Wang\textsuperscript{1,4,5},
    Zhen Huang\textsuperscript{1,4,5},
    Xuefeng Li\textsuperscript{2,4,5},
    Chenglin Li\textsuperscript{3,4},
    Shijie Xia\textsuperscript{2,4,5},
    and Pengfei Liu\textsuperscript{2,4,5}}\\
  {\normalfont\small
    \textsuperscript{1}\,Fudan University\quad
    \textsuperscript{2}\,Shanghai Jiao Tong University\quad
    \textsuperscript{3}\,Zhejiang University}\\
  {\normalfont\small
    \textsuperscript{4}\,Shanghai Innovation Institute\quad
    \textsuperscript{5}\,GAIR\qquad
    \raisebox{-0.06em}{\includegraphics[height=0.9em]{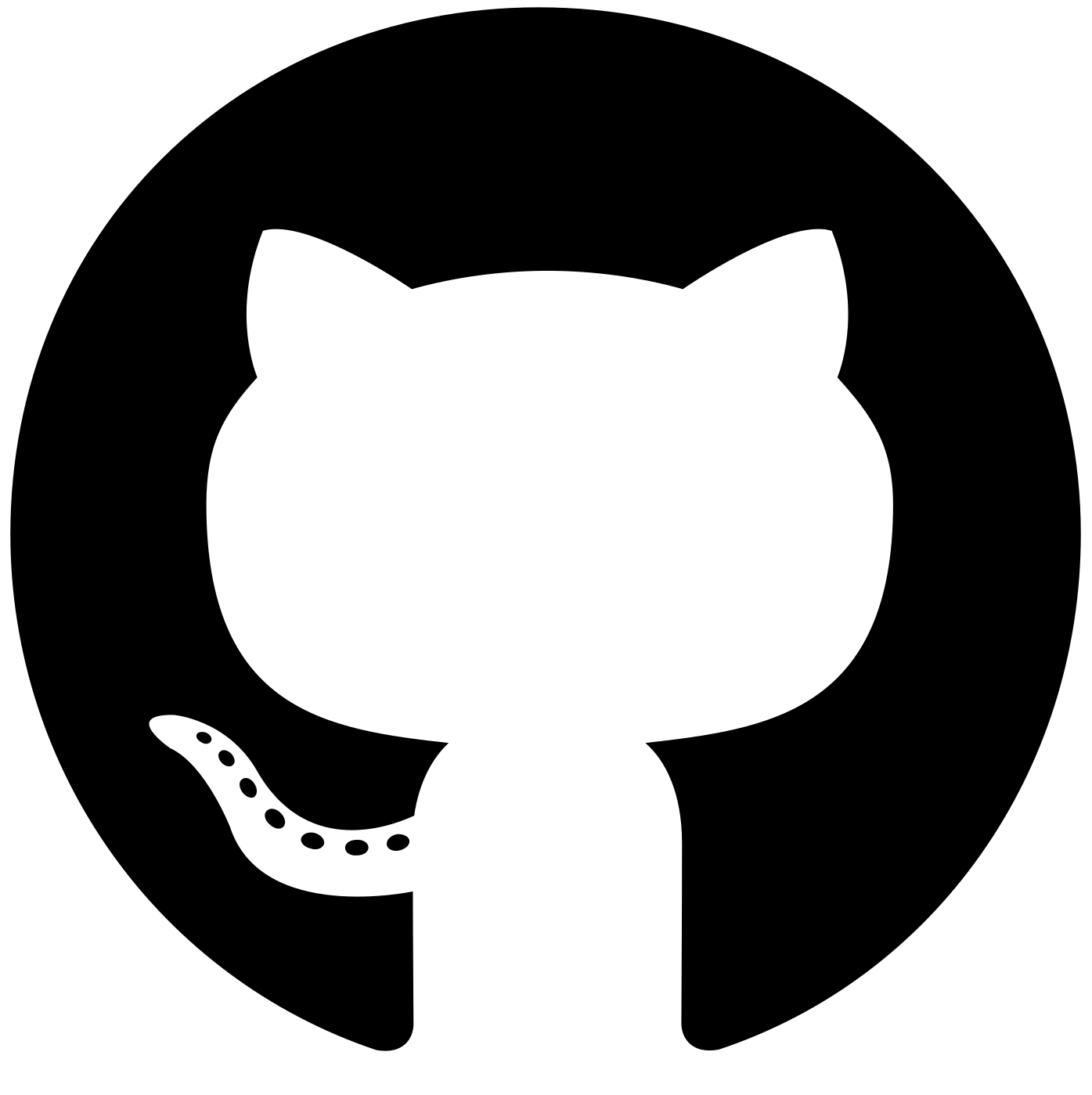}}
    Code: \href{https://github.com/GAIR-NLP/daVinci-Searcher}{\ourmodel}}%
}

\iclrfinalcopy

\begin{document}

\maketitle
\lhead{Preprint}

\begin{abstract}
Deep research agents are increasingly important for solving complex, information-intensive tasks that require sustained search and evidence integration, and training on synthetic trajectories has enabled open-source agents to achieve performance competitive with proprietary systems. We ask: \textit{Can a small set of high-quality trajectories elicit strong deep research capabilities \textbf{data efficiently} through supervised fine-tuning alone?} We introduce \ourmodel, which combines scalable task synthesis with trajectory selection. Our Wikidata-based pipeline constructs challenging, verifiable multi-entity questions, using obfuscated entities and cross-entity constraints to control difficulty and encourage sustained search. We further identify \emph{looping reasoning} in teacher trajectories, where excessively long assistant turns revisit the same hypotheses without progress. Supported by external judge evaluations, our \textit{loop-aware trajectory filtering} uses maximum per-turn reasoning length as a proxy for looping and improves performance without requiring correct final answers. We find a practical sweet spot at 2,000 training trajectories across 4B and 35B students, with no consistent gains from further scaling. Our 35B agent achieves 66.4\% on BrowseComp, 60.8\% on BrowseComp-zh, and a 62.8\% macro average across six research benchmarks, outperforming the same backbone fine-tuned on the substantially larger S1-DR and Red-Searcher datasets.
\end{abstract}

\section{Introduction}

\begingroup
\setlength{\intextsep}{6pt}
\begin{figure}[H]
\centering
\includegraphics[width=0.95\linewidth]{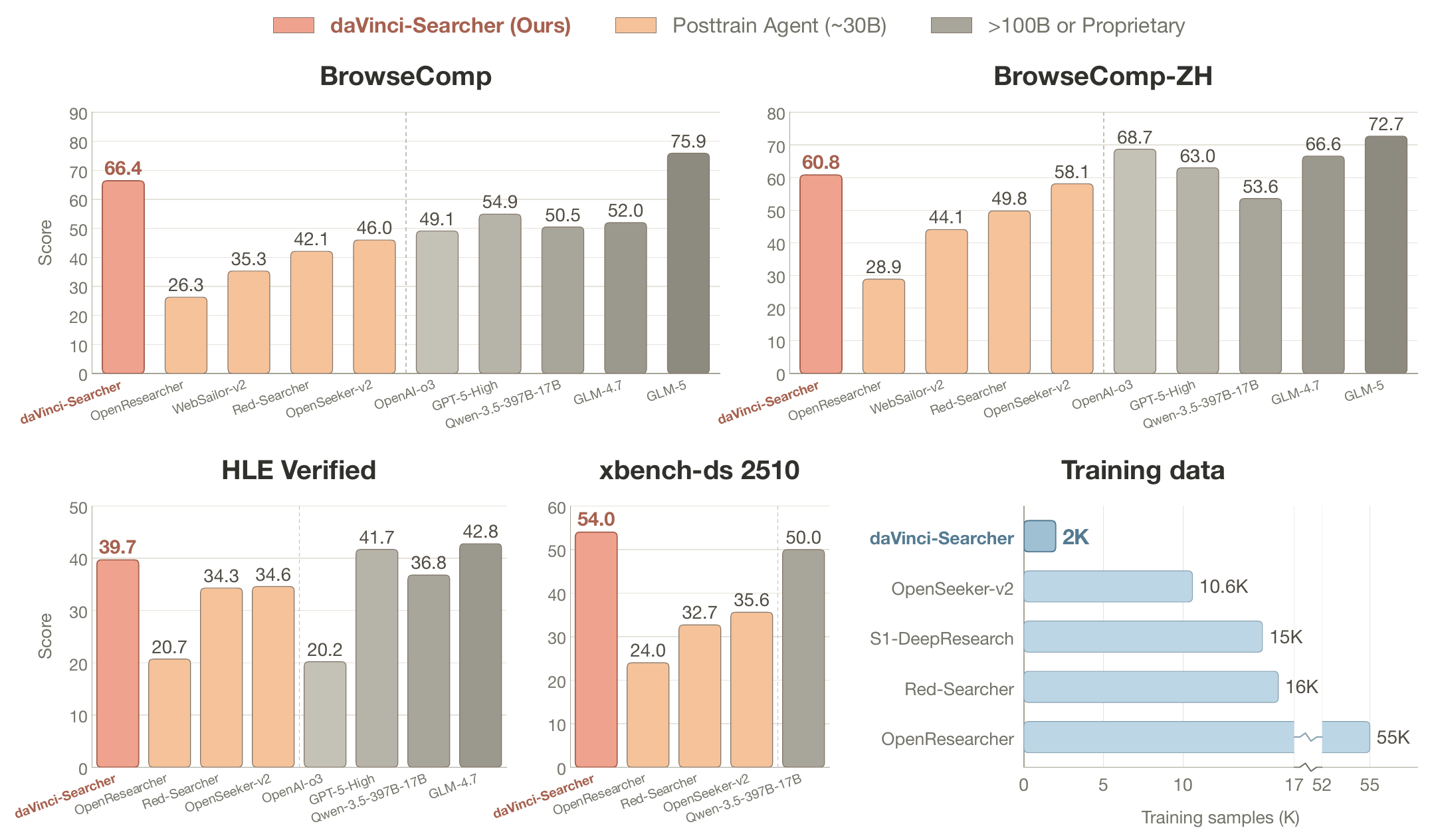}
\caption{Performance comparison on BrowseComp, BrowseComp-ZH, HLE Verified, and xbench-ds 2510, alongside training-data sizes for selected search agents. Our 35B \ourmodel achieves competitive results with SFT on just 2,000 curated trajectories, highlighting its data efficiency.}
\label{fig:overview}
\end{figure}

\clearpage
\endgroup

In the era of large language model (LLM) agents, deep research agents have emerged as an important approach to solving information-intensive problems. By interleaving reasoning, web search, and source inspection, they investigate questions whose evidence is scattered across documents and websites~\citep{yao2023react}. Benchmarks such as BrowseComp highlight the difficulty of this process: an answer may be easy to verify, yet finding it requires sustained search and evidence integration~\citep{wei2025browsecomp}. Developing these capabilities calls for demonstrations of how to plan an investigation, connect evidence across multiple sources, and recover when a search stalls.

Recent efforts such as S1-DeepResearch (S1-DR)~\citep{dong2026s1deepresearch} and Red-Searcher~\citep{chu2026redsearcher} demonstrate that open-source foundation models trained on synthetic data can rival proprietary systems on deep research benchmarks. OpenSeeker and OpenSeeker-v2~\citep{du2026openseeker,du2026openseekerv2} further show that competitive performance can be achieved through a lean supervised fine-tuning (SFT) stage alone, highlighting the importance of training data quality. Prior work on small, high-quality datasets~\citep{ye2025limo,jiang2026davinciagency} motivates us to ask: \emph{Can SFT on only a small set of high-quality trajectories elicit strong deep research capabilities \textbf{data efficiently}?}

Achieving such \textit{data efficiency} requires considering both what a task demands and what its solution trajectory teaches. Questions answerable from memory or a brief lookup offer limited practice in extended research. At the same time, demanding questions can induce a teacher to produce repetitive reasoning that provides poor supervision. A compact training set therefore needs tasks that elicit sustained investigation and trajectories that demonstrate productive research behavior. We introduce \ourmodel, which combines these two forms of data curation to train deep research agents with only 2,000 trajectories through standard supervised fine-tuning alone.

Our approach comprises three stages. \ding{182}~\textbf{Task synthesis with entity scaling.} Building on graph-grounded synthesis~\citep{chu2026redsearcher,du2026openseeker}, we construct Wikidata~\citep{vrandecic2014wikidata} questions with obfuscated entities and cross-entity constraints to control difficulty and require sustained search. Executable queries verify answer uniqueness in the graph, while semantic audits and closed-book screening check faithfulness and retrieval needs. \ding{183}~\textbf{Trajectory synthesis and filtering.} We collect teacher trajectories with web search, webpage inspection, and code execution, then apply \textit{loop-aware trajectory filtering} using maximum per-turn reasoning length, including the final turn, to remove repetitive, unproductive reasoning. Turn-count limits favor sustained tool interaction, and both correct and incorrect trajectories are retained. \ding{184}~\textbf{Data-efficient trajectory SFT.} SFT alone elicits deep research capabilities in 4B and 35B students using only 2,000 filtered trajectories.

Across six research benchmarks, our 35B agent achieves a 62.8\% macro average, including 66.4\% on BrowseComp and 60.8\% on BrowseComp-zh, outperforming the same backbone trained on substantially larger S1-DR and Red-Searcher datasets. Scaling beyond 2,000 trajectories yields no consistent gains across both student sizes. Ablations support removing looping reasoning and suggest that final-answer correctness need not be used as a filtering signal when selecting trajectories for SFT. Discard-all context management improves accuracy at the cost of latency. Together, these findings emphasize task difficulty and trajectory quality over data volume.

Our contributions are threefold:
\begin{itemize}[leftmargin=*,topsep=3pt,itemsep=2pt,parsep=0pt]
    \item We develop a scalable pipeline for generating challenging, verifiable multi-entity research tasks. Using trajectories synthesized for these tasks, we train \ourmodel and demonstrate its competitive performance on deep research benchmarks.
    \item We characterize looping reasoning in teacher demonstrations and introduce \textit{loop-aware trajectory filtering} using maximum per-turn reasoning length as a proxy, supported by independent judge evaluations and SFT ablations of downstream performance.
    \item We train deep research agents \textit{data efficiently} with only 2,000 trajectories. Our analyses and ablation studies examine how data scale, trajectory quality, and context management affect downstream performance across the evaluated models and benchmarks.
\end{itemize}

\section{Related Work}

\paragraph{Synthetic supervision for deep research agents.}
Deep research agents use synthetic tasks and tool-interactive demonstrations to learn sustained information seeking~\citep{tongyideepresearchteam2026tongyideepresearchtechnicalreport,wu2025webdancer,li2025websailor,li2025websailorv2}. Graph-grounded synthesis controls task complexity and evidence dispersion~\citep{chu2026redsearcher,du2026openseeker,dong2026s1deepresearch}, while offline environments enable reproducible trajectory collection~\citep{li2026openresearcher}. ABSeeker adds answer-backtracked credit assignment~\citep{lu2026abseeker}, WebLeaper promotes information-rich seeking~\citep{tao2025webleaper}, and WideSeek and WideSeek-R1 study multi-agent width scaling~\citep{huang2026wideseek,xu2026wideseekr1}. We investigate how task design and trajectory selection support compact SFT, constructing verifiable questions with multiple interacting entity constraints. We compare task sources using a common teacher and student to examine how the resulting demonstrations affect downstream research performance.

\paragraph{Data efficiency and trajectory selection.}
Small, curated datasets can support instruction tuning and reasoning~\citep{zhou2023lima,ye2025limo,muennighoff2025s1}. Data selection further exploits complexity, quality, diversity~\citep{liu2024deita}, gradient influence~\citep{xia2024less}, and learning impact~\citep{li2025limr}. Search-agent training examines trajectory informativeness~\citep{du2026openseekerv2}, final-answer correctness~\citep{li2026openresearcher}, and step-level utility~\citep{lu2026abseeker}. Overthinking analyses and reasoning compression address redundant computation~\citep{chen2024overthinking,xia2025tokenskip,hou2025thinkprune}. Our loop-aware trajectory filtering uses maximum per-turn reasoning length as a proxy for looping while preserving sustained tool interaction and demonstrations with either correct or incorrect answers. Together with a study of training data scale, this identifies a practical SFT setting with 2,000 trajectories for both 4B and 35B students on research benchmarks.

\section{Methods}

\begin{figure}[t]
\centering
\includegraphics[width=\linewidth]{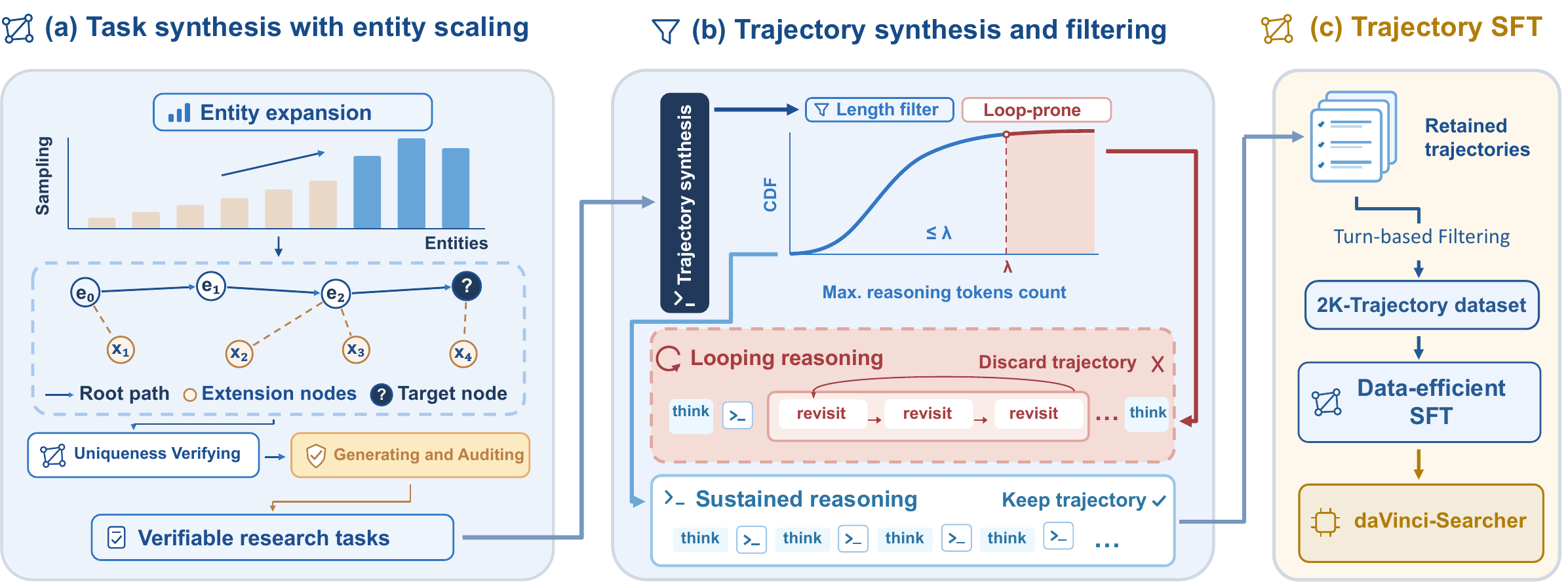}
\caption{Overview of \ourmodel. (a) More obfuscated entities increase task difficulty.
(b) Loop-aware trajectory filtering uses maximum per-turn reasoning length as a proxy for looping.
(c) These steps, along with turn-based filtering, improve \textit{data efficiency} in trajectory SFT.}
\label{fig:orchestrator_training}
\end{figure}

\subsection{Task Formulation}

Following graph-based task synthesis~\citep{chu2026redsearcher,du2026openseeker}, we represent a multi-hop question by a subgraph $\mathbb{G} = (\mathbb{V}, \mathbb{E})$, where $\mathbb{V} = {v_1, v_2, \dots, v_k}$ denotes the set of entity nodes involved in the reasoning process. The relations among these entities define the edges between nodes. Each edge in $\mathbb{E}$ is represented as a triplet $e_i = (v_s, v_t, w)$, where $v_s$ and $v_t$ denote the source and target entities, respectively, and $w$ denotes the relation between them. A larger number of entities generally corresponds to a longer reasoning chain and a more complex evidence graph. Given a subgraph $\mathbb{G}$, a synthetic query can be generated using the following distribution:

\begin{equation}
q \sim \pi_{gen}(q \mid \mathbb{G})
\end{equation}

We represent a tool-interactive trajectory as a ReAct-style sequence of reasoning, actions, and observations~\citep{yao2023react}. At each step, the agent performs reasoning, invokes a tool, and receives the corresponding observation. This process continues until the agent obtains sufficient information and produces a final answer. The trajectory can be represented as:

\begin{equation}
t = (\tau_1, a_1, o_1, \dots, \tau_T, a_T, o_T, \tau_{T+1}, y)
\end{equation}

where $\tau_i$, $a_i$, and $o_i$ denote the reasoning trace, tool action, and observation at step $i$, respectively, and $y$ denotes the final answer. By increasing the complexity of the subgraph structure, we can construct questions that require additional reasoning hops across multiple connected entities.

\subsection{Task Synthesis with Entity Scaling}
\label{sec:framework}

To unlock deep research capabilities with high \textbf{\textit{data efficiency}}, we design tasks requiring sustained retrieval and evidence integration. Existing works like~\citep{chu2026redsearcher} advocates complex question subgraphs with cyclic or diamond topologies, but such structural complexity may introduce topological shortcuts for direct entity matching and induce superficial reasoning. We propose a simple but effective strategy: scaling the number of obfuscated entities along a linear root path (Figure~\ref{fig:orchestrator_training}(a)), an agent identify them from relational clues and connect them through factual relations.

\paragraph{Obfuscated entity scaling.}
We instantiate Wikidata subgraphs within Leiden communities~\citep{traag2019leiden} for topical coherence (\S\ref{app:leiden_graph_construction}). We use $\alpha$-dropping to limit entity reuse (\S\ref{app:question_subgraph_instantiation}). We replace root entity names with context-dependent descriptions of functional roles and relations to other root and extension entities, encouraging deep reasoning rather than direct entity matching. We define:
\begin{equation}
N_{\mathrm{obf}}(q)=|\mathbb{V}_{\mathrm{root}}|=m,\qquad
k=|\mathbb{V}|=m+n_{\mathrm{ext}}.
\label{eq:root_path_difficulty}
\end{equation}
Here, $\mathbb{V}_{\mathrm{root}}=(v_1,\ldots,v_m)$ is the root path ending at the answer. Its length $m=N_{\mathrm{obf}}(q)$ counts obfuscated entities and controls structural difficulty, with a proportionate number $n_{\mathrm{ext}}$ of extension entities and $k$ entities in total. Explicitly named extension entities link to root entities to help disambiguate the target. We require at least two distinct relation types and preserve relevant qualifiers, including temporal constraints, to support executable queries. Figure~\ref{fig:tool_call_distribution} compares trajectory lengths across root-path lengths, showing how obfuscated entity counts affect research steps.

\paragraph{Verifying answer uniqueness.}
To validate that each question has a unique answer supported by factual evidence, we execute a conjunctive query encoding its subgraph relations and qualifiers against the latest available Wikidata snapshot, whose broad coverage of millions of entities and fine-grained structured relations provides a rich factual basis for verification. This ensures answer existence, uniqueness, and factual grounding in authoritative web knowledge (\S\ref{app:answer_uniqueness_verification}).

\paragraph{Generating and auditing questions.}
We verbalize verified subgraphs with templates and use an LLM to rewrite these structured descriptions as questions. An LLM judge then selects a candidate question~\citep{zheng2023judging} (\S\ref{app:natural_language_question_synthesis}). An independent constraint-level audit rejects reversed relations, incorrect target references, reassigned facts, and unsupported claims. We retain only questions that a capable LLM fails to answer correctly in every sampled closed-book attempt, favoring tasks that require external retrieval (\S\ref{app:multi_stage_quality_filtering}). Appendix~\ref{app:synthesized_task_examples} presents example question graphs.

\subsection{Trajectory Synthesis and Loop-Aware Trajectory Filtering}
\label{sec:traj_synthesis}

\subsubsection{Tool Protocol for Trajectory Synthesis}

The agent has access to three tools for web search, web visit, and code execution, as summarized in Table~\ref{tab:trajectory_tools} in Appendix~\ref{app:trajectory_tools}. (1) \textit{Web search}: we employ widely-used Serper\footnote{https://serper.dev/} as the search backend and return the top 50 relevant documents by default to provide broad coverage of information from the open web and reduce the risk that exposure bias causes the model to converge on a suboptimal answer. (2) \textit{Web visit} also uses Serper as its backend. To limit context growth from irrelevant webpage content, an external LLM\footnote{All external LLMs below default to gpt-oss-120b~\citep{openai2025gptoss}, including the webpage summarizer and answer judge, while the agent trajectory generator uses the separate teacher model specified below.} summarizes the retrieved pages and extracts relevant snippets before returning them to the agent. (3) \textit{Code execution} tool enables the model to write and execute Python code in an isolated sandbox for computation and analysis of information gathered during the investigation.

\subsubsection{Loop-Aware Trajectory Filtering}
\label{sec:reasoning_token_filter}

Longer reasoning turns are more likely to exhibit \emph{looping reasoning}, revisiting the same keywords, hypotheses, and intermediate conclusions without progress, and Figure~\ref{fig:orchestrator_training}(b) marks this \emph{loop-prone} region. We observe this across teachers and tasks from OpenSeeker~\citep{du2026openseeker} and S1-DR~\citep{dong2026s1deepresearch} (Figures~\ref{fig:reasoning_token_analysis} and~\ref{fig:qwen35_final_reasoning_cdf}). Maximum per-turn reasoning length captures isolated long turns hidden by trajectory averages. It correlates strongly with independent loop scores and selects similar subsets (Figure~\ref{fig:reasoning_pattern_scatter}), motivating \textit{loop-aware trajectory filtering}.

We collect ReAct trajectories using a teacher LLM\footnote{We use DeepSeek-V4-Flash-0731 from the DeepSeek-V4 family~\citep{deepseek2026v4}.}. From the rollout pool $\mathcal{D}_{\mathrm{rollout}}$, we retain:
\begin{equation}
\begin{aligned}
R_{\max}(t)
&= \max_{1 \leq i \leq T(t)+1} |\tau_i|_{\mathrm{tok}}, \\
\mathcal{D}_{\mathrm{keep}}
&= \left\{t \in \mathcal{D}_{\mathrm{rollout}}
\,\middle|\,
R_{\max}(t) \leq \lambda,\quad 10 < T(t) < 200
\right\}.
\end{aligned}
\label{eq:reasoning_token_filter}
\end{equation}
Here, $T(t)$ indicates tool-interaction counts, $|\tau_i|_{\mathrm{tok}}$ counts reasoning tokens in assistant turn $i$, and $\lambda$ is the per-turn limit. To ensure that each trajectory contains sufficient high-quality tool interactions without an excessively long interaction history, we follow OpenSeeker-v2~\citep{du2026openseekerv2} and retain only trajectories with more than 10 and fewer than 200 tool calls. We retain both correct and incorrect trajectories because either can demonstrate useful research strategies and reasoning patterns, motivated by OpenResearcher~\citep{li2026openresearcher}, and we discuss this choice in Section~\ref{sec:correctness_filter}.

\vspace{-4pt}
\subsection{Data-Efficient Trajectory SFT}
\label{sec:data_efficient_sft}
\vspace{-4pt}

From the retained pool, we uniformly sample trajectories to construct SFT datasets of different sizes (Figure~\ref{fig:orchestrator_training}(c)). We fine-tune the student with the standard cross-entropy objective, computing loss only on assistant tokens. Our data-size study exhibits a \emph{less is more} effect: performance does not improve monotonically as more trajectories are added. We identify 2,000 trajectories as a practical sweet spot that achieves near-best performance among the evaluated scales and use this setting for our reported models. Section~\ref{sec:main_results} and Figure~\ref{fig:avg_performance} examine how performance varies with training-set size.

\vspace{-6pt}
\section{Experiments}
\label{sec:exp}

\subsection{Setup}
\label{sec:main_setup}

\begin{table}[h]
\centering
\caption{Performance comparison across six benchmarks. The highest scores within each model category are in \textbf{bold}. \colorbox{black!8}{Gray} shading indicates our model. Overall is the macro average, reported only when all six benchmark scores are available. BC denotes BrowseComp; dashes indicate unavailable values. \textsuperscript{\(\dagger\)} denotes official results; \textsuperscript{\(\ddagger\)} denotes results reported in OpenSeeker-v2~\citep{du2026openseekerv2}. All other results are obtained using our evaluation protocol and reported as the average of $3$ runs (\textsuperscript{\(\S\)} denotes the discard-all context management strategy).}
\label{tab:main}
\small
\setlength{\tabcolsep}{3pt}
\renewcommand{\arraystretch}{1.60}
\resizebox{\textwidth}{!}{%
\begin{tabular}{@{}l*{8}{>{\raggedright\arraybackslash}m{56pt}}l@{}}
\toprule
\textbf{Model} & \makecell[l]{\textbf{Model}\\\textbf{Size}} & \makecell[l]{\textbf{Training}\\\textbf{Size}} & \mainbenchmarkheader{BC-zh} & \mainbenchmarkheader{BC} & \mainbenchmarkheader{BC-plus} & \mainbenchmarkheader{HLE Verified} & \mainbenchmarkheader{GAIA-text} & \makecell[l]{\textbf{xbench-ds}\\\textbf{2510}} & \textbf{Overall} \\
\midrule
\multicolumn{10}{@{}l@{}}{\textit{Proprietary Systems}} \\
\midrule
\citedmodel{Claude-4-Opus}{anthropic2025claude4} & -- & -- & 37.4\textsuperscript{\(\dagger\)} & 18.8\textsuperscript{\(\dagger\)} & -- & -- & -- & -- & -- \\
\citedmodel{Claude-4-5-Sonnet}{anthropic2025claude45} & -- & -- & 42.4\textsuperscript{\(\dagger\)} & 24.1\textsuperscript{\(\dagger\)} & -- & 32.0\textsuperscript{\(\dagger\)} & -- & -- & -- \\
\citedmodel{GPT-5-High}{singh2026openaigpt5card} & -- & -- & 63.0\textsuperscript{\(\dagger\)} & \textbf{54.9}\textsuperscript{\(\dagger\)} & -- & \textbf{41.7}\textsuperscript{\(\dagger\)} & -- & -- & -- \\
\citedmodel{OpenAI Deep Research}{openai2025deepresearch} & -- & -- & 42.9\textsuperscript{\(\dagger\)} & 51.5\textsuperscript{\(\dagger\)} & -- & 26.6\textsuperscript{\(\dagger\)} & -- & -- & -- \\
\citedmodel{OpenAI-o3}{openai2025o3o4mini} & -- & -- & \textbf{68.7}\textsuperscript{\(\dagger\)} & 49.1\textsuperscript{\(\dagger\)} & -- & 20.2\textsuperscript{\(\dagger\)} & -- & -- & -- \\
\midrule
\multicolumn{10}{@{}l@{}}{\textit{Open-Source Foundation Models}} \\
\midrule
\citedmodel{DeepSeek-V4-Pro-Max}{deepseek2026v4} & 1.6T & -- & -- & \textbf{83.4}\textsuperscript{\(\dagger\)} & -- & -- & -- & \textbf{80.0}\textsuperscript{\(\dagger\)} & -- \\
\citedmodel{Qwen3.5-397B-A17B}{qwen2026qwen35} & 397B & -- & -- & -- & 59.4\textsuperscript{\(\S\)} & 36.8 & \textbf{77.1} & 50.0 & -- \\
\citedmodel{GLM-4.7}{zai2025glm47} & 358B & -- & 66.6\textsuperscript{\(\ddagger\)} & 52.0\textsuperscript{\(\ddagger\)} & \textbf{70.2}\textsuperscript{\(\dagger\)} & \textbf{42.8}\textsuperscript{\(\ddagger\)} & -- & -- & -- \\
\citedmodel{GLM-5}{glm5team2026glm5vibecodingagentic} & 744B & -- & \textbf{72.7}\textsuperscript{\(\dagger\)} & 75.9\textsuperscript{\(\dagger\)} & -- & -- & -- & -- & -- \\
\citedmodel{Qwen-3.5-35B-A3B}{qwen2026qwen35} & 35B & -- & 43.8\textsuperscript{\(\S\)} & 34.6\textsuperscript{\(\S\)} & 63.9\textsuperscript{\(\S\)} & 36.4 & 66.7 & 36.0 & \textbf{46.9} \\
\citedmodel{Qwen-3.5-4B}{qwen2026qwen35} & 4B & -- & 29.5\textsuperscript{\(\S\)} & 25.6\textsuperscript{\(\S\)} & 55.4\textsuperscript{\(\S\)} & 29.0 & 67.0 & 32.3 & 39.8 \\
\midrule
\multicolumn{10}{@{}l@{}}{\textit{Post-Training Search Agents}} \\
\midrule
\citedmodel{OpenResearcher}{li2026openresearcher} & 30B & 55K & 28.9\textsuperscript{\(\S\)} & 26.3\textsuperscript{\(\dagger\)} & 54.8\textsuperscript{\(\dagger\)} & 20.7 & 64.1\textsuperscript{\(\dagger\)} & 24.0 & 36.5 \\
\citedmodel{Tongyi-DeepResearch}{tongyideepresearchteam2026tongyideepresearchtechnicalreport} & 30B & -- & 46.7\textsuperscript{\(\dagger\)} & 43.4\textsuperscript{\(\dagger\)} & -- & -- & 70.9\textsuperscript{\(\dagger\)} & -- & -- \\
\citedmodel{WebSailor-V2}{li2025websailorv2} & 30B & >30K & 44.1\textsuperscript{\(\dagger\)} & 35.3\textsuperscript{\(\dagger\)} & -- & -- & -- & -- & -- \\
\citedmodel{Red-Searcher}{chu2026redsearcher} & 30B & 15K + 1K & 49.8\textsuperscript{\(\ddagger\)} & 42.1\textsuperscript{\(\ddagger\)} & 60.4\textsuperscript{\(\S\)} & 34.3\textsuperscript{\(\dagger\)} & 80.1\textsuperscript{\(\dagger\)} & 32.7 & 49.9 \\
\citedmodel{OpenSeeker}{du2026openseeker} & 30B & 11.7K & 48.4\textsuperscript{\(\dagger\)} & 29.5\textsuperscript{\(\dagger\)} & -- & -- & -- & -- & -- \\
\citedmodel{OpenSeeker-v2}{du2026openseekerv2} & 30B & 10.6K & 58.1\textsuperscript{\(\dagger\)} & 46.0\textsuperscript{\(\dagger\)} & -- & 34.6\textsuperscript{\(\dagger\)} & -- & 35.6 & -- \\
\midrule
\makecell[l]{\textbf{Qwen3.5-35B-A3B +}\\~~\textit{S1-DR}} & 35B & 15K & 41.7\textsuperscript{\(\S\)} & 33.0\textsuperscript{\(\S\)} & 60.9\textsuperscript{\(\S\)} & 34.7 & 63.6 & 34.3 & 44.7 \\
\makecell[l]{\textbf{Qwen3.5-35B-A3B +}\\~~\textit{Red-Searcher}} & 35B & 10K\footnotemark & 46.9\textsuperscript{\(\S\)} & 37.0\textsuperscript{\(\S\)} & 68.4\textsuperscript{\(\S\)} & 39.0 & 71.4 & 38.5 & 50.2 \\
\rowcolor{black!8}
\textbf{\ourmodel{}-4B} & 4B & 2K & 53.9\textsuperscript{\(\S\)} & 57.8\textsuperscript{\(\S\)} & 64.8\textsuperscript{\(\S\)} & 34.3 & 72.1 & 47.1 & 55.0 \\
\rowcolor{black!8}
\textbf{\ourmodel{}-35B} & 35B & 2K & \textbf{60.8}\textsuperscript{\(\S\)} & \textbf{66.4}\textsuperscript{\(\S\)} & \textbf{73.6}\textsuperscript{\(\S\)} & \textbf{39.7} & \textbf{82.0} & \textbf{54.0} & \textbf{62.8} \\
\bottomrule
\end{tabular}%
}
\end{table}

\paragraph{Training Configuration.}
We develop \ourmodel, a deep research agent initialized from Qwen3.5-35B-A3B~\citep{qwen2026qwen35}, which uses a mixture of experts (MoE) architecture. We train the model with a standard cross entropy loss computed exclusively on tokens in assistant turns of agent trajectories, while instruction and observation tokens are masked out of the loss. Table~\ref{tab:sft_config} provides the detailed training configuration.
Since high quality agent trajectories tend to be long, we extend the context length to 256K tokens and use context parallelism to accommodate the resulting memory requirements. To improve training throughput, we adopt a sample packing strategy that concatenates multiple examples into a single training sequence up to the maximum context length. The attention mask restricts self attention to tokens within each example, preventing information leakage between packed examples. This strategy substantially improves GPU utilization.

\paragraph{Evaluation Configuration.}
We evaluate long-horizon research on BrowseComp~\citep{wei2025browsecomp}, BrowseComp-zh~\citep{zhou2025browsecompzh}, BrowseComp-Plus~\citep{chen2025browsecompplus}, HLE Verified~\citep{zhai2026hleverified}, derived from Humanity's Last Exam~\citep{phan2026humanitysexam}, the text subset of GAIA~\citep{mialon2023gaia}, and xbench-DeepSearch~\citep{xbench2025deepsearch}, using its 2510 release. We report pass@1 scores averaged over three runs and use an external model as the judge~\citep{zheng2023judging}. We aggregate five sampled judgments, adapting the self-consistency principle~\citep{wang2022selfconsistency} to reduce sensitivity to the variability of individual model judgments when scoring each final answer.

\paragraph{Baselines.}
We compare \ourmodel with three model categories. Proprietary systems include the Claude series~\citep{anthropic2025claude4,anthropic2025claude45}, OpenAI-o3~\citep{openai2025o3o4mini}, OpenAI Deep Research~\citep{openai2025deepresearch}, and GPT-5-High~\citep{singh2026openaigpt5card}. Open source foundation models include DeepSeek-V4-Pro-Max~\citep{deepseek2026v4}, the Qwen3.5 family (397B-A17B, 35B-A3B, and 4B)~\citep{qwen2026qwen35}, GLM-4.7~\citep{zai2025glm47}, and GLM-5~\citep{glm5team2026glm5vibecodingagentic}. Open source search agents specialized through posttraining include OpenResearcher~\citep{li2026openresearcher}, Tongyi-DeepResearch~\citep{tongyideepresearchteam2026tongyideepresearchtechnicalreport}, WebSailor-V2~\citep{li2025websailorv2}, Red-Searcher~\citep{chu2026redsearcher}, OpenSeeker~\citep{du2026openseeker}, and OpenSeeker-v2~\citep{du2026openseekerv2}. Table~\ref{tab:main} marks officially reported results with \textsuperscript{\(\dagger\)} to distinguish them from results obtained in our evaluation.

\footnotetext{For a fair SFT-only comparison with \ourmodel, we use merely the $10$K text SFT examples from Red-Searcher, excluding its $5$K multimodal examples and additional 1K RL examples.}

\paragraph{Inference Configuration.}
We cap each task at 300 interaction turns and apply a 150-minute time limit independently to each attempt. The model may issue multiple tool calls in each turn, and we impose no explicit cap on the total number of tool calls. For benchmarks in the BrowseComp family, we adopt the \emph{Discard-all} context management strategy used in the DeepSeek-V3.2 technical report~\citep{deepseek2025v32} to mitigate the decline in search efficiency caused by erroneous and lengthy interaction histories. Discard-all attempts do not share a single time budget: the total generation time for a task accumulates across attempts and can therefore exceed 150 minutes.

\subsection{Main Results and Analysis}
\label{sec:main_results}

Table~\ref{tab:main} shows that \ourmodel{}-35B achieves 60.8\%, 66.4\%, 73.6\%, 39.7\%, 82.0\%, and 54.0\% on BC-zh, BC, BC-plus, HLE Verified, GAIA-text, and xbench-ds 2510, respectively. Our 35B model also matches or surpasses much larger foundation models and leading proprietary systems on multiple benchmarks. Relative to the Qwen3.5-35B-A3B base model, these results represent absolute gains of 31.8 and 17.0 percentage points on BrowseComp and BrowseComp-zh, respectively. We also fine-tune the same backbone on S1-DR (15K examples) and Red-Searcher (10K), obtaining average scores of 44.7\% and 50.2\%, below \ourmodel{}-35B's 62.8\% with only 2K examples. Red-Searcher improves the base model's average of 46.9\% by just 3.3 points, indicating limited gains in deep research. These comparisons support the importance of both query and trajectory quality in achieving \textbf{\textit{data efficiency}} through task construction and loop-aware trajectory filtering.

\Needspace{16\baselineskip}
\begin{wrapfigure}[15]{r}{0.48\textwidth}
\vspace{-6pt}
\centering
\captionsetup{font=small,skip=4pt}
\includegraphics[width=\linewidth]{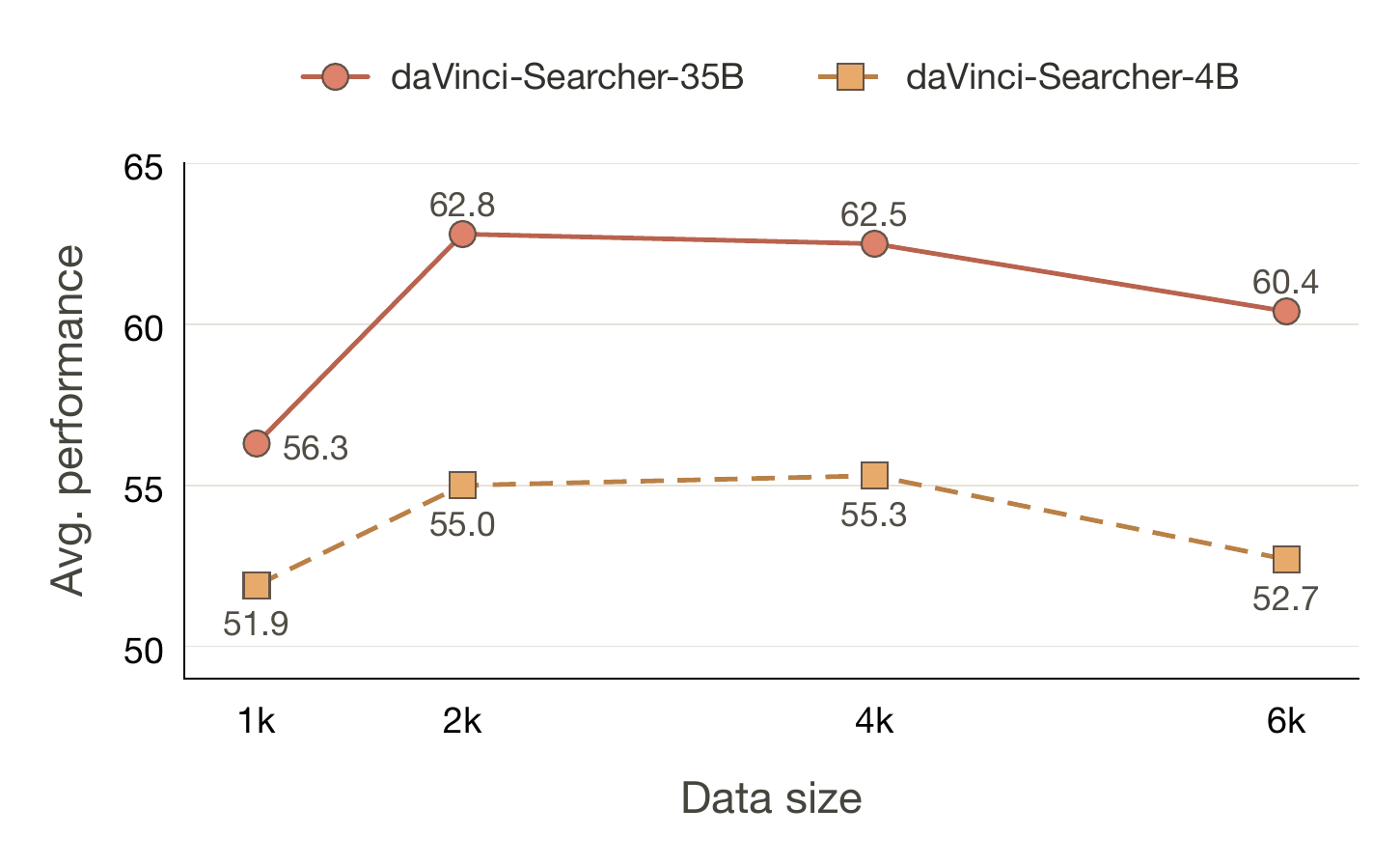}
\caption{Average scores across training data sizes. The 4B and 35B models perform near their best with 2,000 trajectories, more data offers little gain.}
\label{fig:avg_performance}
\end{wrapfigure}

\paragraph{Less Is More Effect.}
\ourmodel achieves stronger performance with only 2,000 training trajectories than Red-Searcher, OpenSeeker, and OpenSeeker-v2~\citep{chu2026redsearcher,du2026openseeker,du2026openseekerv2}, which use substantially larger posttraining datasets. Figure~\ref{fig:avg_performance} further shows that scaling our filtered training set does not yield monotonic improvements. Increasing from 1,000 to 2,000 trajectories raises the average scores of the 35B and 4B models to 62.8\% and 55.0\%, respectively. Doubling the dataset to 4,000 brings little change, while 6,000 lowers the scores to 60.4\% and 52.7\%. The 2,000-trajectory setting achieves the best observed 35B result and is within 0.3 percentage points of the best 4B result. This practical \emph{less is more} effect supports our compact training configuration and emphasizes the value of curated trajectories when allocating a limited supervision budget across the evaluated student models.

\WFclear
\Needspace{16\baselineskip}
\begin{wrapfigure}{r}{0.45\textwidth}
\centering
\captionsetup{font=small,skip=4pt}
\includegraphics[width=\linewidth]{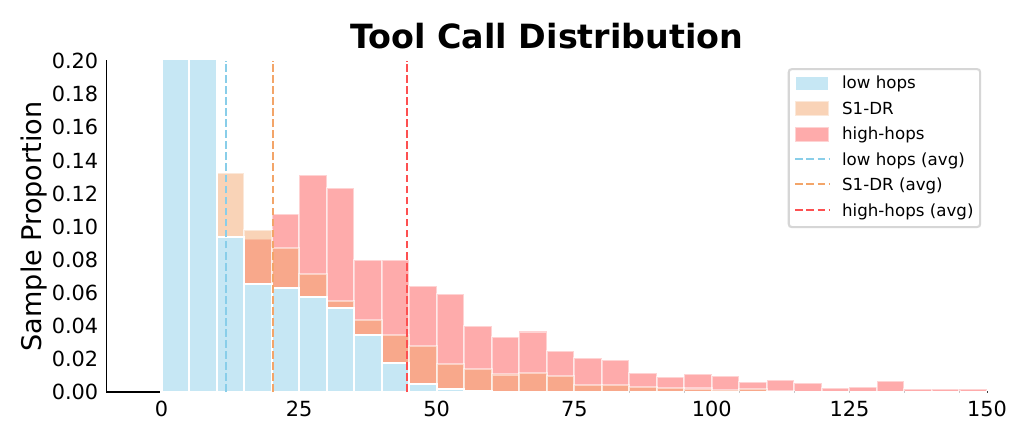}
\caption{Tool calls across task groups. High-hop tasks involve more calls than low-hop and S1-DR tasks, indicating greater retrieval demands.}
\label{fig:tool_call_distribution}
\end{wrapfigure}

\paragraph{Tool Call Distribution of SFT Trajectories.}
Tool call counts in synthesized trajectories provide an indicator of task quality: harder questions require more extensive retrieval and thus more calls. Stronger base models such as Qwen3.5 therefore motivate more challenging tasks. We compare \ourmodel tasks obtained through entity scaling (high-hop) with low-hop counterparts involving fewer obfuscated entities. As shown in Figure~\ref{fig:tool_call_distribution}, high-hop trajectories typically involve more tool calls, whereas many low-hop trajectories contain fewer than 25 calls. The distribution for S1-DR~\citep{dong2026s1deepresearch} is closer to that of our low-hop tasks. In a controlled comparison, regenerating S1-DR trajectories with our teacher reduces mean tool calls from 20.3 to 12.8, compared with 44.6 for high-hop and 11.7 for low-hop tasks. These results suggest that entity scaling increases retrieval demands even for a strong teacher model; more details on the experimental setup are provided in Appendix~\ref{app:root_path_tool_calls}.

\Needspace{15\baselineskip}
\begin{wrapfigure}[12]{r}{0.38\textwidth}
\vspace{-6pt}
\centering
\captionsetup{font=small,skip=4pt}
\includegraphics[width=\linewidth]{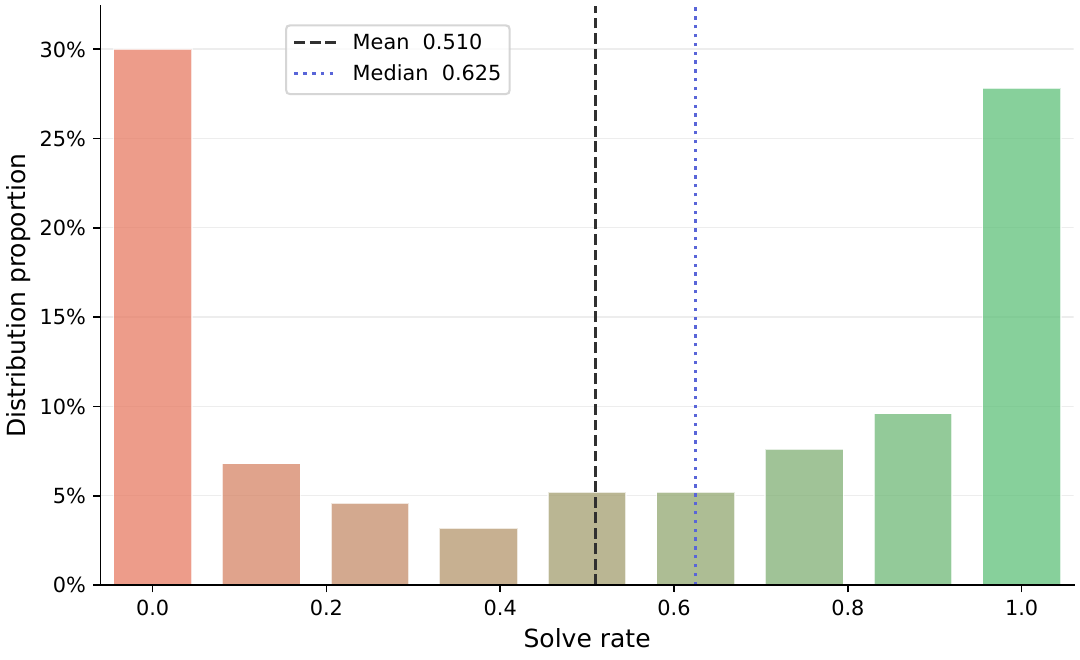}
\caption{Synthesized task solve rates. Most tasks are either rarely or reliably solved, forming a bimodal distribution.}
\label{fig:solve_rate_distribution}
\vspace{6pt}
\end{wrapfigure}

\paragraph{Solve Rates of Synthesized Tasks.}
We sample $k=8$ trajectories for each synthesized task and measure its solve rate as the fraction of attempts that yield a correct answer. Figure~\ref{fig:solve_rate_distribution} reveals a bimodal distribution: more than 35\% of tasks have solve rates at or near zero, indicating highly challenging examples, while more than 30\% have solve rates above 80\%, indicating that they can be solved reliably. The remaining tasks occupy an intermediate region near the boundary of the teacher model's capabilities. This finding closely resembles the observation reported by OpenResearcher~\citep{li2026openresearcher}, although we use DeepSeek-V4-Flash-0731 as a stronger teacher model to generate these trajectories.

\WFclear

\begin{figure}[!t]
\centering
\begin{minipage}[t]{0.32\linewidth}
\centering
\includegraphics[width=\linewidth]{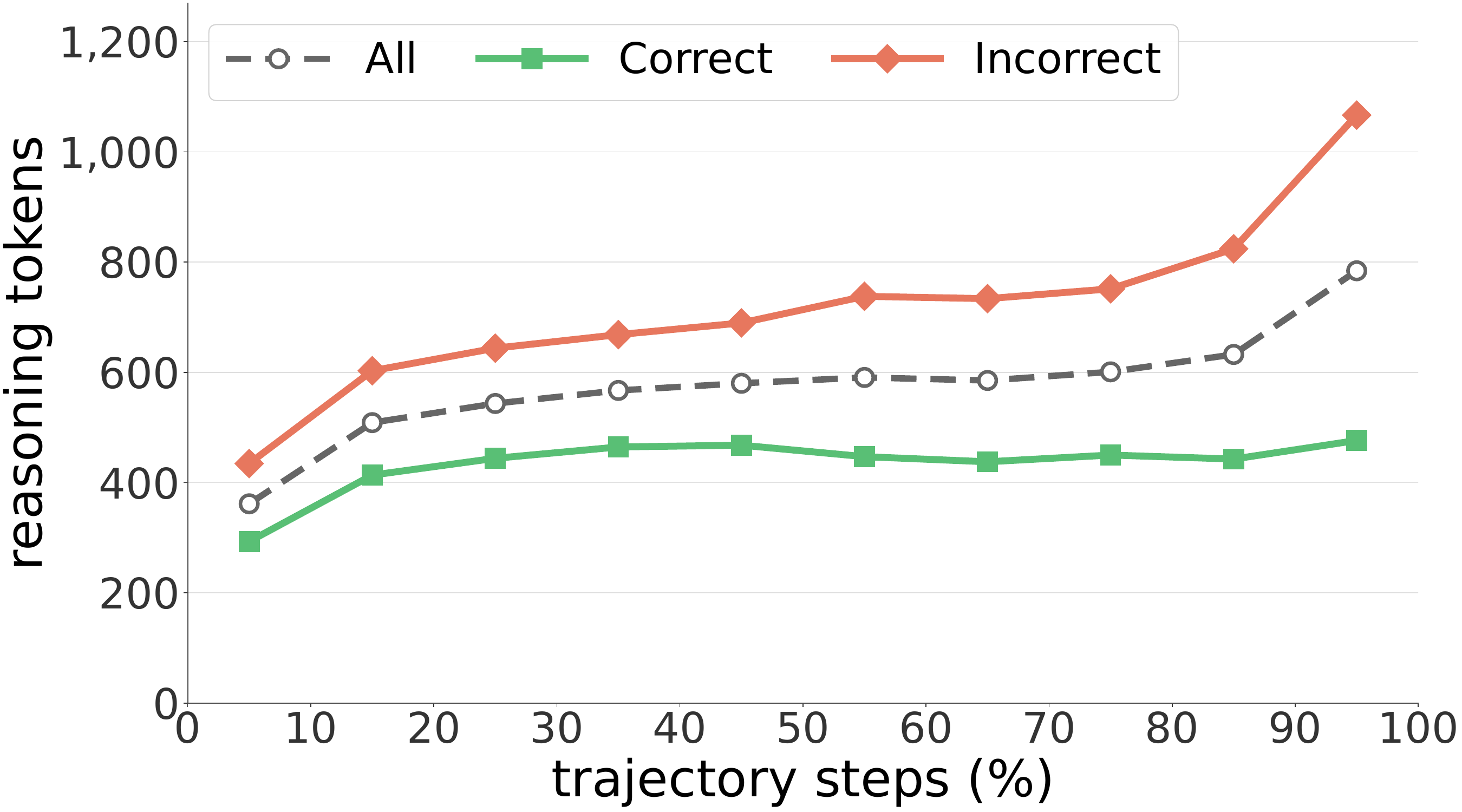}
\end{minipage}
\hfill
\begin{minipage}[t]{0.32\linewidth}
\centering
\includegraphics[width=\linewidth]{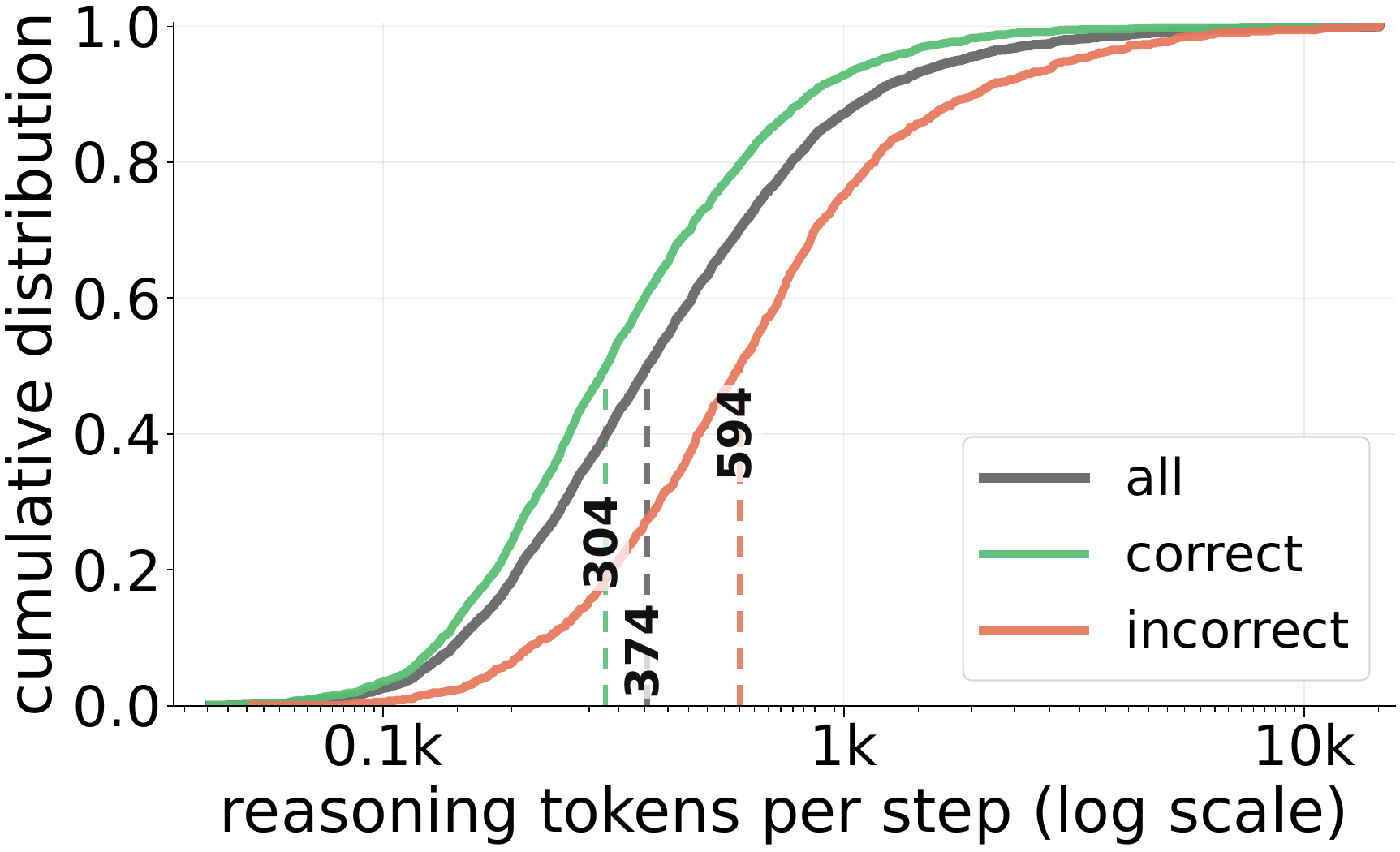}
\end{minipage}
\hfill
\begin{minipage}[t]{0.32\linewidth}
\centering
\includegraphics[width=\linewidth]{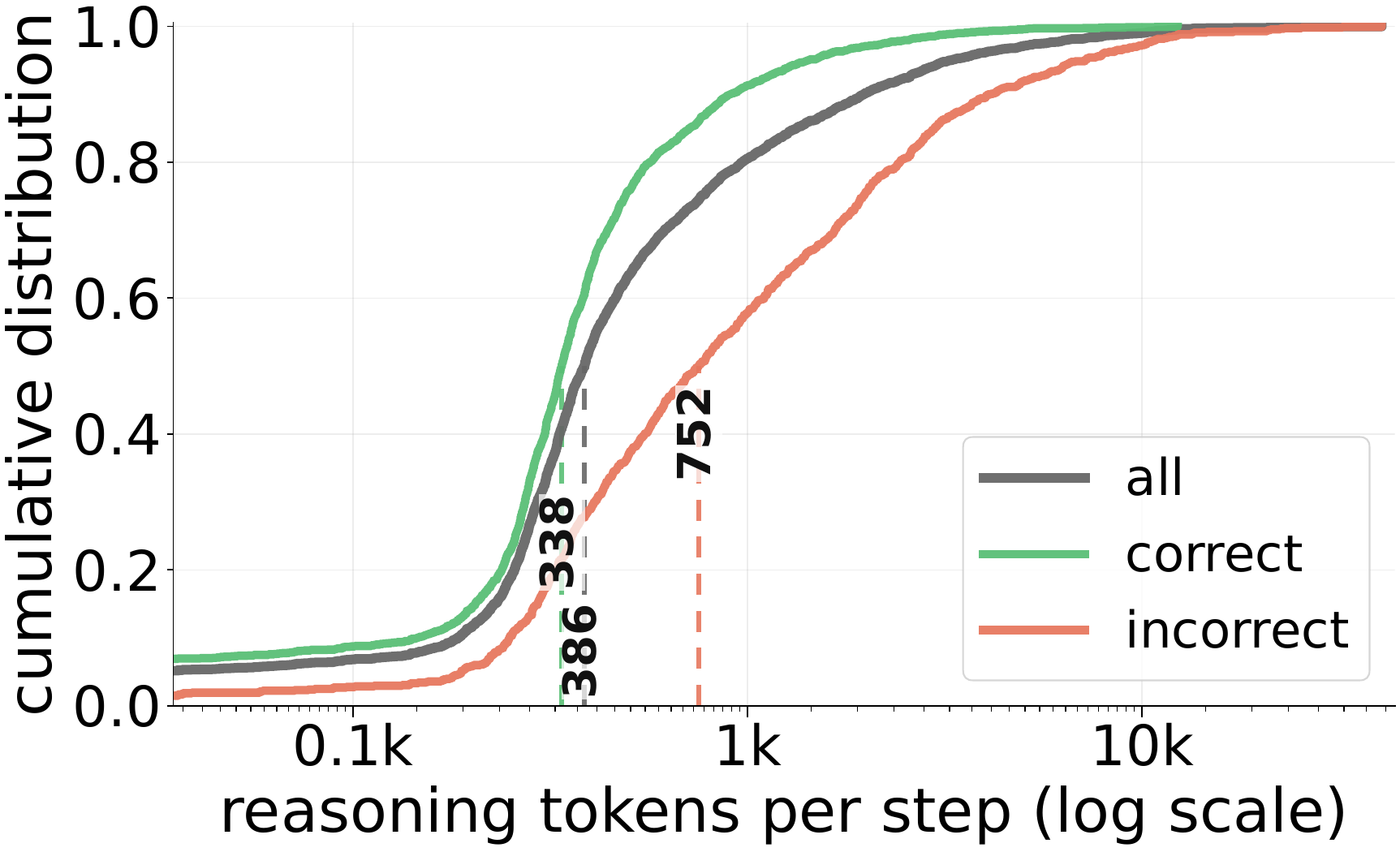}
\end{minipage}
\caption{Per-turn reasoning tokens in synthesized training trajectories, grouped by outcome. \textbf{Left:} reasoning token trends over normalized trajectory progress. \textbf{Middle:} cumulative distribution of mean token counts per assistant step. \textbf{Right:} cumulative distribution of tokens in the final assistant step.}
\vspace{-5pt}
\label{fig:reasoning_token_analysis}
\end{figure}

\paragraph{Reasoning Length Analysis in Synthesized Trajectories.}
Figure~\ref{fig:reasoning_token_analysis} (left) shows that reasoning length in correct trajectories stabilizes or decreases after an initial rise, whereas incorrect trajectories exhibit sustained growth and a sharp increase in the final 10\% of steps. The cumulative distributions in the middle and right panels show the same separation between trajectories with correct and incorrect answers: the median per-trajectory mean is 304 tokens for correct trajectories versus 594 for incorrect ones, while final-step medians are 338 and 752, respectively. Incorrect trajectories also show a pronounced tail beyond 1,000 tokens. These patterns are consistent with increasing uncertainty during unsuccessful searches, particularly as the agent approaches its final answer.

Appendix~\ref{app:thinking_token_distributions} provides stage-specific distributions (Figure~\ref{fig:stage_reasoning_tokens_cdf}), and Appendix~\ref{app:qwen35_final_reasoning} reports final-turn distributions with Qwen3.5-397B-A17B as the teacher. Figure~\ref{fig:final_thinking_violin} further compares Qwen3~\citep{yang2025qwen3} and Qwen3.5~\citep{qwen2026qwen35} SFT checkpoints, showing that models based on Qwen3 are more prone to excessively long reasoning than the corresponding Qwen3.5 models.

\section{Discussions and Analysis}

\Needspace{15\baselineskip}
\subsection{Loop-Aware Trajectory Filtering}
\label{sec:reasoning_length_analysis}

\begin{wrapfigure}{r}{0.40\textwidth}
\vspace{-10pt}
\centering
\begin{minipage}{\linewidth}
\centering
\small
\setlength{\tabcolsep}{3pt}
\renewcommand{\arraystretch}{1.2}
\captionsetup{font=small,skip=6pt,position=top,justification=justified,singlelinecheck=false}
\captionof{table}{Loop-aware trajectory filtering ablation. BC-zh and BC accuracy rise by 21.7 and 33.8 percentage points, respectively.}
\label{tab:reasoning_filter}
\begin{tabular*}{\linewidth}{@{\extracolsep{\fill}}lrr@{}}
\toprule
 & \textbf{BC-zh} & \textbf{BC} \\
\midrule
\textit{w/ loop-aware filtering}    & \textbf{60.8} & \textbf{66.4} \\
\textit{w/o loop-aware filtering} & 39.1 & 32.6 \\
\bottomrule
\end{tabular*}
\end{minipage}
\par\vspace{4pt}
\begin{minipage}{\linewidth}
\centering
\captionsetup{font=small,skip=6pt}
\includegraphics[width=\linewidth]{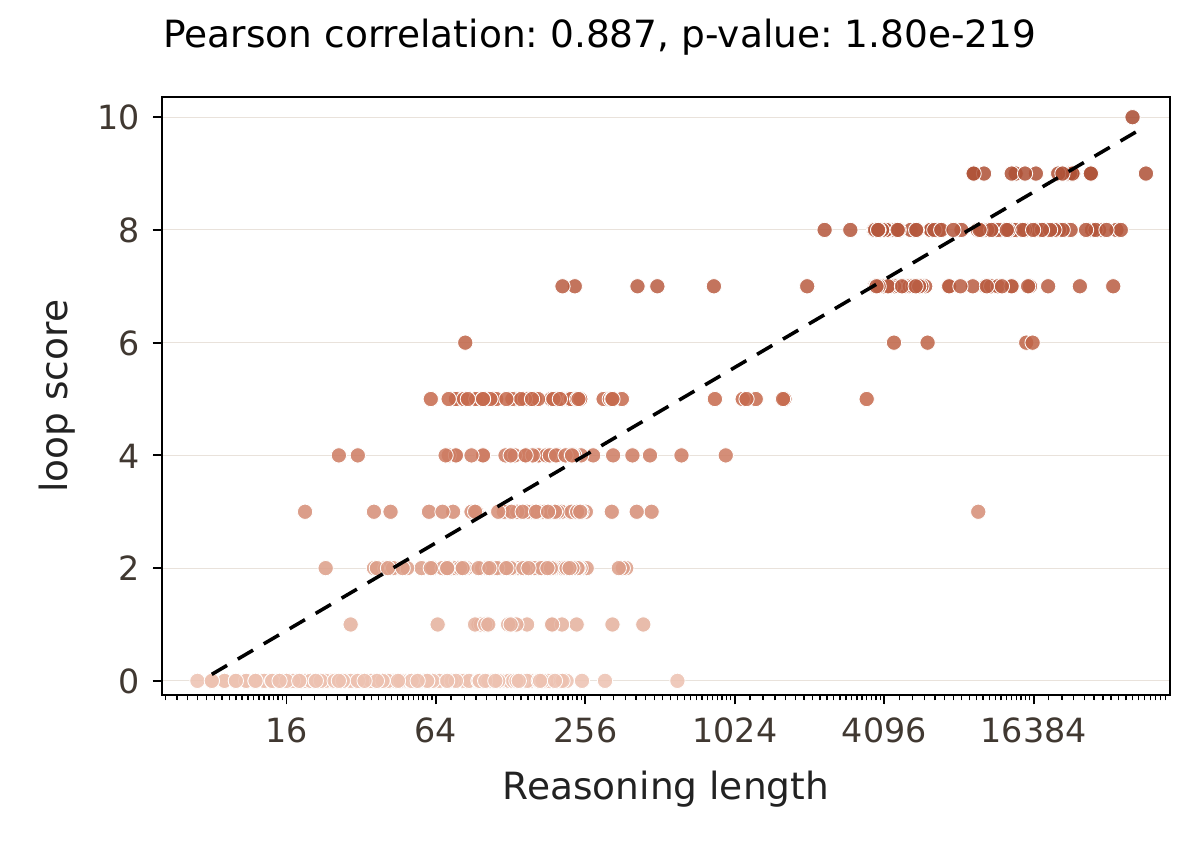}
\caption{Per-turn reasoning length and loop score. Their strong correlation motivates loop-aware trajectory filtering.}
\label{fig:reasoning_pattern_scatter}
\end{minipage}
\end{wrapfigure}

We observe \emph{looping reasoning}: models revisit keywords, hypotheses, or intermediate conclusions without progress. Attention maps show recurring diagonal bands during looping and less regular patterns otherwise (Appendix~\ref{app:attention_visualizations}). An external LLM assigns a \emph{loop score} from 0 (none) to 10 (almost entirely looping), using semantic repetition rather than length or answer correctness (Appendix~\ref{app:loop_scoring_prompt}). Across 648 random reasoning segments, this score correlates strongly with per-turn reasoning length (Pearson $r=0.887$; Figure~\ref{fig:reasoning_pattern_scatter}), indicating a \emph{loop-prone} region at longer reasoning lengths. We use maximum per-turn reasoning length as a proxy for loop-aware trajectory filtering.

Table~\ref{tab:reasoning_filter} shows that filtering raises BC-zh accuracy from 39.1\% to 60.8\% and BC-en from 32.6\% to 66.4\%, gains of 21.7 and 33.8 percentage points. This complements the correctness and data-size analyses (Section~\ref{sec:correctness_filter}; Figure~\ref{fig:avg_performance}): reasoning traces provide a selection signal beyond final-answer labels, supporting a focus on trajectory quality. These gains support loop-aware filtering and highlight the importance of removing unproductive reasoning patterns from SFT supervision for deep research agents.

\WFclear

\vspace{4pt}
\Needspace{12\baselineskip}
\subsection{Final-Answer Correctness as a Filtering Signal for Trajectory SFT}
\label{sec:correctness_filter}

\begin{wraptable}[9]{r}{0.48\textwidth}
\vspace{-10pt}
\centering
\small
\setlength{\tabcolsep}{3pt}
\renewcommand{\arraystretch}{1.2}
\captionsetup{font=small,skip=6pt,justification=justified,singlelinecheck=false}
\caption{Correctness as a filtering signal. Correct and mixed trajectories achieve similar mean accuracy; incorrect trajectories alone yield lower accuracy.}
\label{tab:correctness_filter}
\begin{tabular*}{\linewidth}{@{\extracolsep{\fill}}lrrr@{}}
\toprule
\textbf{Training Trajectories} & \textbf{BC-zh} & \textbf{BC-en} & \textbf{avg.} \\
\midrule
\textit{correct}                     & \textbf{63.3} & 64.1          & \textbf{63.7} \\
\textit{incorrect}                   & 54.3          & 52.7          & 53.5          \\
\textit{\textbf{mixed}} & 60.8          & \textbf{66.4} & 63.6          \\
\bottomrule
\end{tabular*}
\end{wraptable}

The offline experiments in OpenResearcher~\citep{li2026openresearcher} suggest that final-answer correctness alone may not determine a trajectory's training value. We examine whether this finding also holds for synthetic trajectories generated through interaction with the open web. Our results in Table~\ref{tab:correctness_filter} indicate that it does not hold universally. In our setting, training on correct trajectories alone and on an approximately balanced mixture of correct and incorrect trajectories yields nearly identical average performance across BC-zh and BC-en (63.7\% and 63.6\%, respectively). However, training exclusively on incorrect trajectories leads to a substantial performance drop, from 63.6\% for the mixture to 53.5\% across the same two benchmarks.

We hypothesize that this degradation stems from a distributional shift between correct and incorrect trajectories: when trained exclusively on incorrect trajectories, the model may learn erroneous patterns that impair downstream performance. The reasoning-token analysis in Figure~\ref{fig:reasoning_token_analysis} provides further evidence consistent with this hypothesis. In particular, the right panel shows a pronounced difference in the distribution of reasoning-token counts in the final assistant step, suggesting that trajectories with incorrect answers exhibit markedly different reasoning behavior in the final assistant step from trajectories that eventually produce a correct final answer to the research question.

\Needspace{20\baselineskip}
\subsection{Effect of Discard-all Context Management}
\label{sec:discard_all}

\begin{wrapfigure}{r}{0.48\textwidth}
\centering
\begin{minipage}{\linewidth}
\centering
\captionsetup{font=small,skip=4pt}
\includegraphics[width=\linewidth]{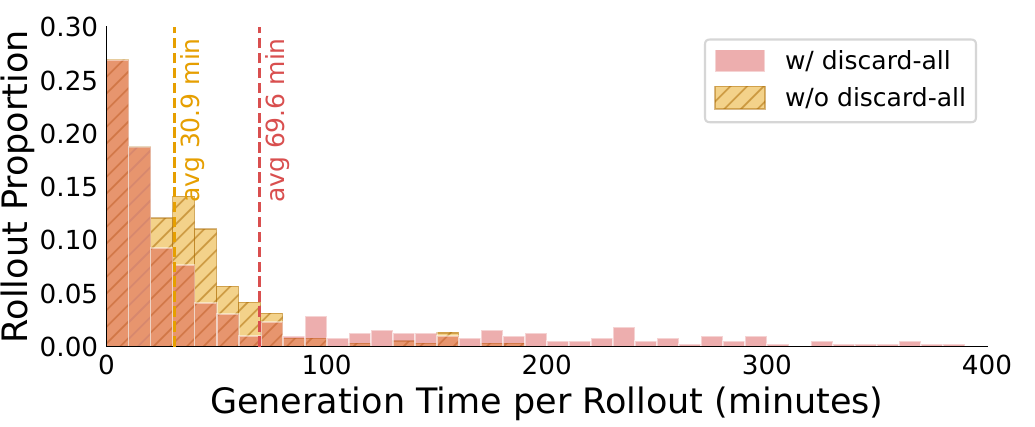}
\caption{Discard-all more than doubles mean BC generation time, from 30.9 to 69.6 minutes per task, and produces a more pronounced long tail.}
\label{fig:bc_wall_time_distribution}
\end{minipage}
\par\vspace{2pt}
\begin{minipage}{\linewidth}
\centering
\captionsetup{font=small,skip=4pt}
\includegraphics[width=\linewidth]{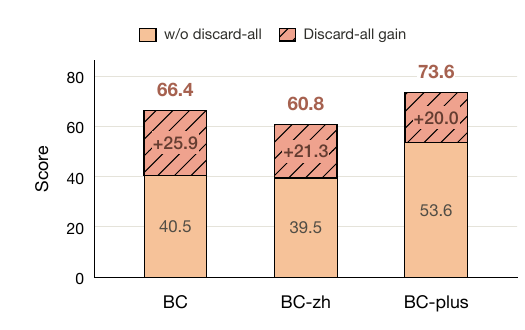}
\caption{Discard-all consistently improves accuracy across BC, BC-zh, and BC-plus, with gains of 25.9, 21.3, and 20.0 percentage points, respectively.}
\label{fig:discard_all_ablation}
\end{minipage}
\end{wrapfigure}

Discard-all context management substantially improves accuracy across the BrowseComp benchmarks. As shown in Figure~\ref{fig:discard_all_ablation}, enabling discard-all yields gains of 25.9, 21.3, and 20.0 percentage points on BC, BC-zh, and BC-plus, respectively. These results identify inference-time history management as a contributor to performance alongside task construction and loop-aware trajectory filtering. Comparisons of training data therefore need to account for the context-management policy used to evaluate the models being compared.

The accuracy gains are accompanied by longer generation times. In Figure~\ref{fig:bc_wall_time_distribution}, mean total generation time on BC increases from 30.9 to 69.6 minutes per task (approximately $2.25\times$), with a more pronounced long tail under discard-all. The 150-minute limit applies independently to each attempt, so the accumulated time across attempts can exceed this limit. The additional distributions in Appendix~\ref{app:wall_time_distributions} show the same trend on BC-zh (18.8 to 38.6 minutes) and BC-plus (4.1 to 6.7 minutes). These results show an accuracy--latency trade-off. Our compact-data finding concerns the amount of SFT supervision; inference-time search remains a separate contributor to both performance and computational cost for the same trained model.

\WFclear

\section{Conclusion}

We presented \ourmodel, showing that strong deep research capabilities can be elicited through SFT on just 2,000 curated trajectories. Our approach targets \textbf{\textit{data efficiency}} by jointly considering what a task demands and what its solution trajectory teaches. Verifiable multi-entity questions encourage sustained search, with the number of obfuscated entities controlling difficulty. Loop-aware trajectory filtering uses maximum per-turn reasoning length to remove demonstrations with looping reasoning while preserving tool interaction and supervision from either correct or incorrect answers. External judge evaluations and SFT ablations support this proxy for looping. The resulting 35B agent achieves 66.4\% on BrowseComp, 60.8\% on BrowseComp-zh, and a 62.8\% macro average across six research benchmarks. Across 4B and 35B students, expanding the dataset beyond 2,000 trajectories offers limited gains, highlighting the importance of task demands and trajectory quality when allocating supervision. Context-management ablations further show that inference-time search affects both accuracy and latency. Future work can investigate how these curation principles transfer across teachers and support data-efficient learning on more open-ended research tasks.

\subsection*{AI use statement}
We used AI tools to polish the manuscript and AI agents to assist with part of the code development and refinement tasks.
We also used DeepSeek-V4-Flash-0731 for query and agent trajectory generation, and gpt-oss-120b for external evaluation scoring and webpage summarization.

\bibliography{ref}
\bibliographystyle{iclr2027_conference}

\clearpage
\appendix

\section{Additional Wall-Time Distributions}
\label{app:wall_time_distributions}

\begin{figure}[H]
\centering
\begin{minipage}[t]{0.49\linewidth}
\vspace{0pt}
\centering
\includegraphics[width=\linewidth]{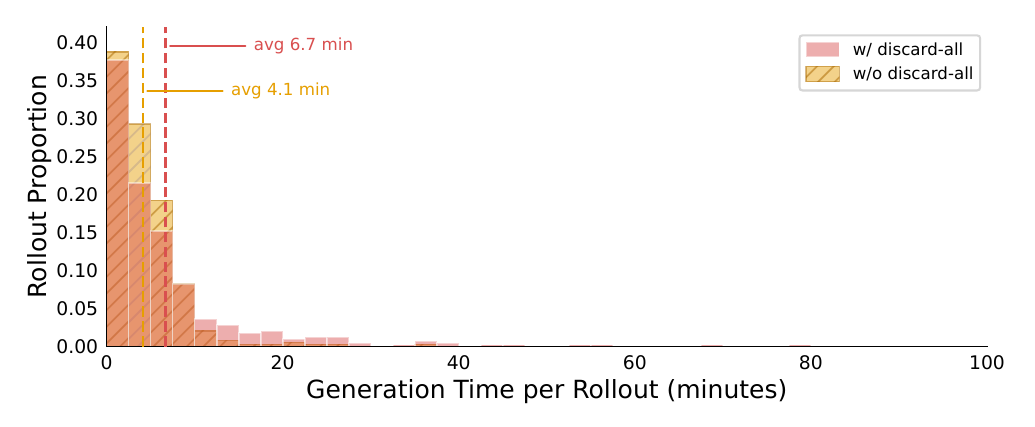}
\caption{Total generation time per BC+ task across attempts, with and without discard-all context management.}
\label{fig:bc_plus_wall_time_distribution}
\end{minipage}\hfill
\begin{minipage}[t]{0.49\linewidth}
\vspace{0pt}
\centering
\includegraphics[width=\linewidth]{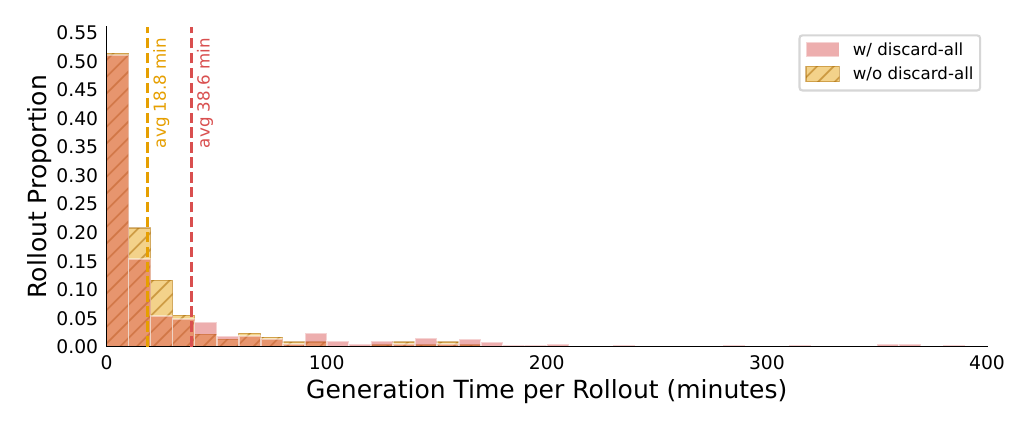}
\caption{Total generation time per BC-zh task across attempts, with and without discard-all context management.}
\label{fig:bc_zh_wall_time_distribution}
\end{minipage}
\end{figure}

\section{Thinking-Token Distributions}
\label{app:thinking_token_distributions}

\begin{figure}[H]
\centering
\includegraphics[width=\linewidth]{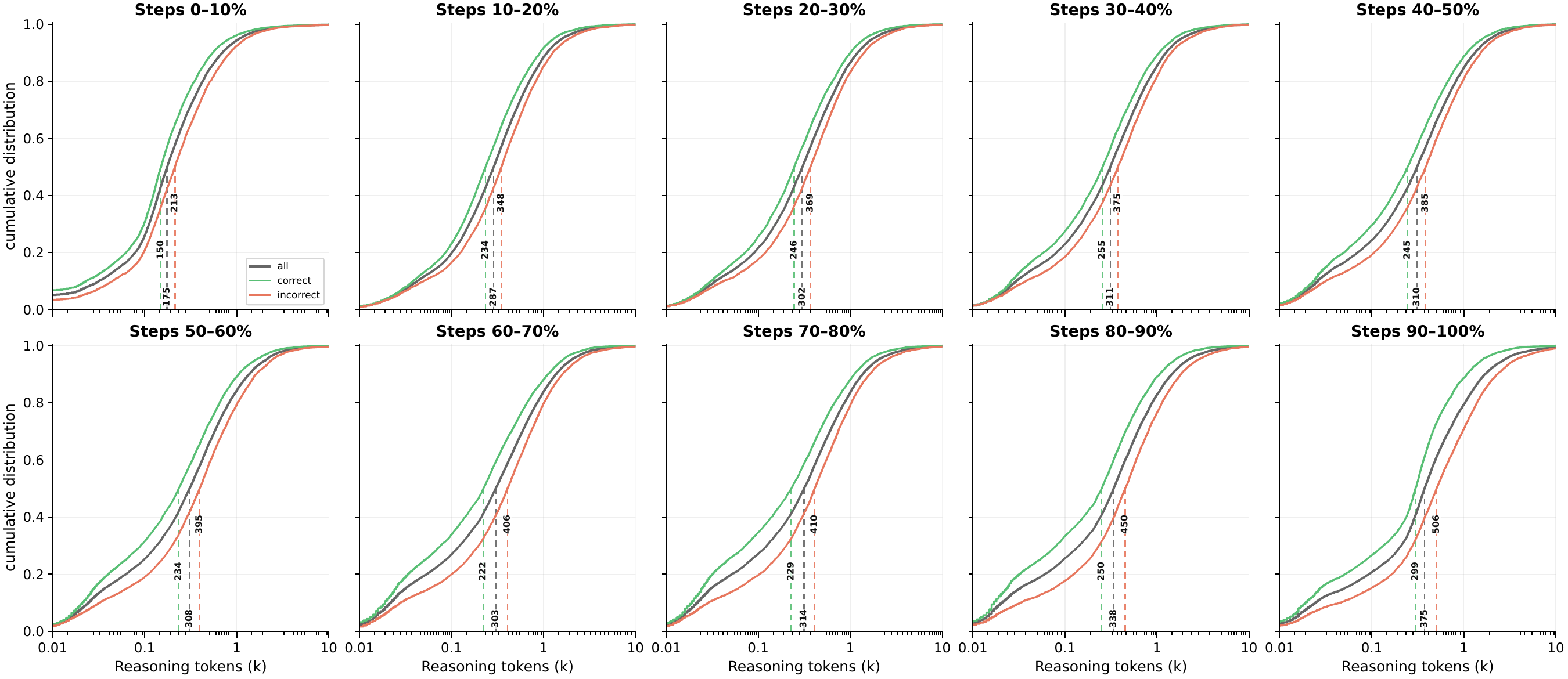}
\caption{Cumulative distributions of reasoning tokens per step across ten normalized training trajectory stages, reported for all, correct, and incorrect trajectories. Each panel corresponds to one 10\% interval of trajectory progress.}
\label{fig:stage_reasoning_tokens_cdf}
\end{figure}

\begin{figure}[H]
\centering
\begin{minipage}[t]{0.49\linewidth}
\centering
\includegraphics[width=\linewidth]{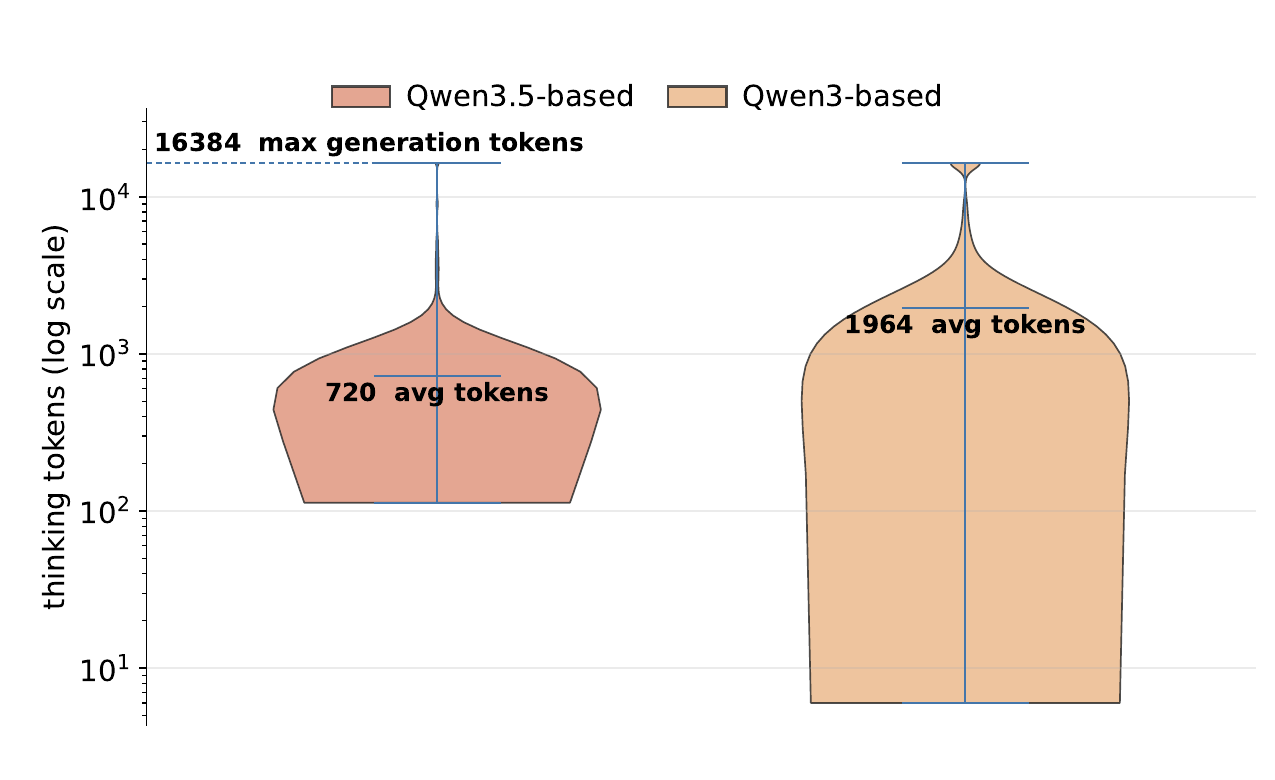}
\end{minipage}
\hfill
\begin{minipage}[t]{0.49\linewidth}
\centering
\includegraphics[width=\linewidth]{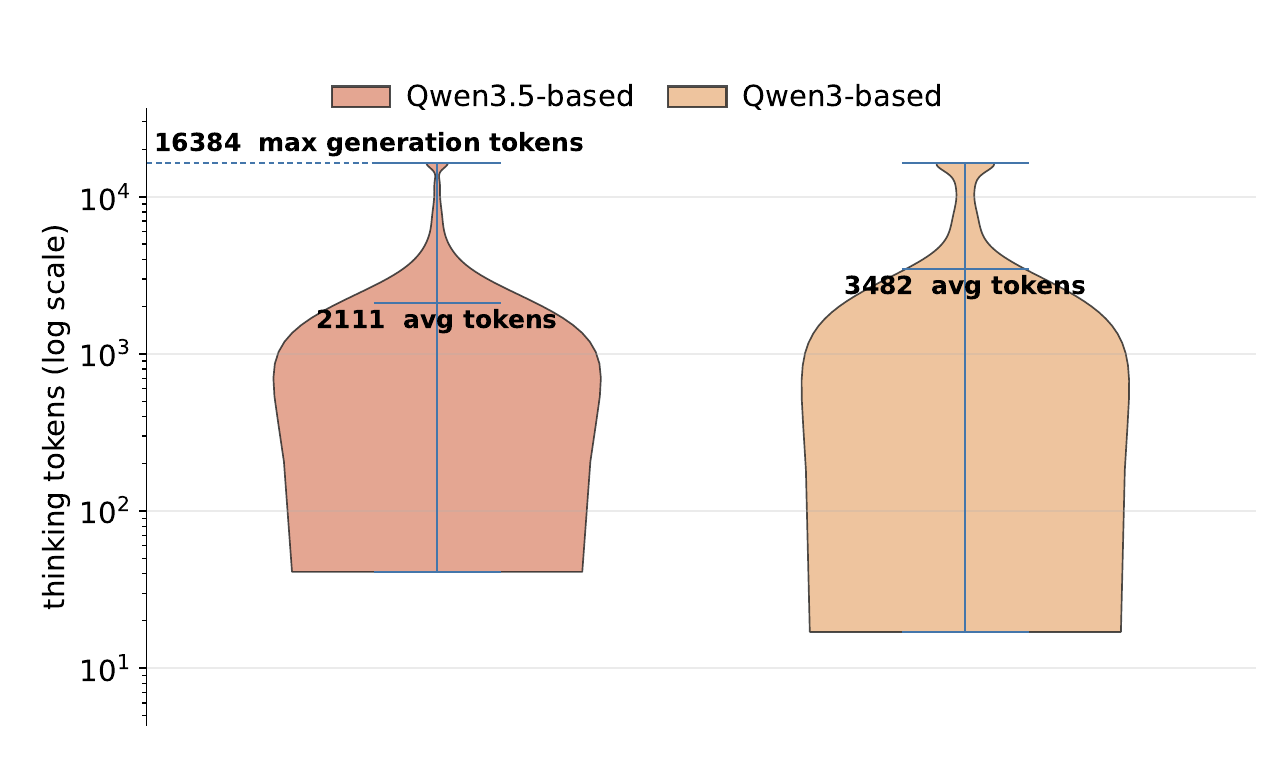}
\end{minipage}
\caption{Final-answer thinking-token distributions in benchmark evaluations for Qwen3.5-based and Qwen3-based SFT checkpoints. \textbf{Left:} BC+. \textbf{Right:} HLE.}
\label{fig:final_thinking_violin}
\end{figure}
\clearpage

\section{Final-Turn Reasoning with a Qwen3.5 Teacher}
\label{app:qwen35_final_reasoning}

\begin{figure}[H]
\centering
\includegraphics[width=0.4\linewidth]{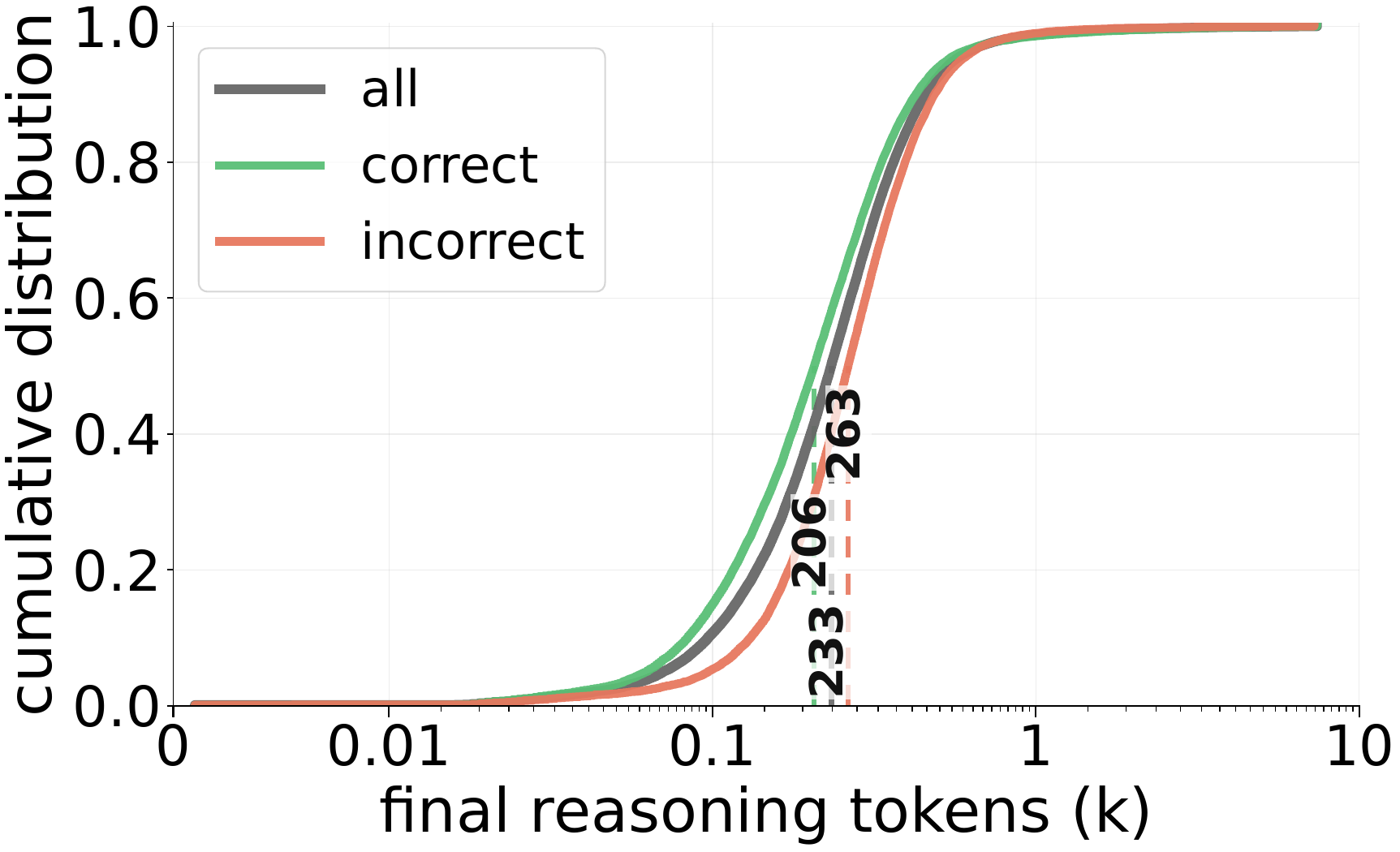}
\caption{Cumulative distributions of reasoning-token counts in the final assistant turn of trajectories generated with Qwen3.5-397B-A17B as the teacher. Curves show all trajectories and the subsets with correct and incorrect final answers. Dashed lines mark the medians.}
\label{fig:qwen35_final_reasoning_cdf}
\end{figure}

\section{Supervised Fine-Tuning Configuration}
\label{app:sft_config}

Table~\ref{tab:sft_config} summarizes the supervised fine-tuning configuration for Qwen3.5-35B-A3B.

\begin{table}[htbp]
    \centering
    \caption{Supervised fine-tuning configuration.}
    \label{tab:sft_config}
    \small
    \begin{tabular}{ll}
        \toprule
        \textbf{Hyperparameter} & \textbf{Value} \\
        \midrule
        Training epochs & 2 \\
        Maximum context length & 262,144 \\
        Global batch size & 32 \\
        \midrule
        Optimizer & Adam~\citep{kingma2014adam} \\
        Peak learning rate & $2 \times 10^{-6}$ \\
        Minimum learning rate & $2 \times 10^{-7}$ \\
        Learning rate schedule & Cosine decay \\
        Warmup ratio & 0.03 \\
        Adam $\beta_1$, $\beta_2$ & 0.9, 0.95 \\
        Adam $\epsilon$ & $10^{-8}$ \\
        Gradient clipping norm & 1.0 \\
        \midrule
        Training precision & BF16 \\
        Dynamic batching & Enabled \\
        Tensor parallelism & 4 \\
        Context parallelism & 2 \\
        Expert parallelism & 8 \\
        Activation recomputation & Full, uniform (1 layer) \\
        Optimizer CPU offloading & Enabled \\
        Number of GPUs & 8 \\
        \bottomrule
    \end{tabular}
\end{table}

\section{Comparison with Red-Searcher Tasks}
\label{app:red_searcher_tasks}

We use tasks from Red-Searcher~\citep{chu2026redsearcher} to synthesize trajectories with DeepSeek-V4-Flash-0731~\citep{deepseek2026v4} and apply the same loop-aware trajectory filtering and turn-count limits used for \ourmodel. We fine-tune Qwen3.5-35B-A3B on the resulting training trajectories and compare its performance with \ourmodel{}-35B in Table~\ref{tab:red_searcher_tasks}.

\begin{table}[H]
\centering
\small
\setlength{\tabcolsep}{3pt}
\renewcommand{\arraystretch}{1.25}
\caption{Comparison with Red-Searcher tasks under the identical trajectory synthesis pipeline.}
\label{tab:red_searcher_tasks}
\resizebox{\textwidth}{!}{%
\begin{tabular}{@{}l*{7}{>{\raggedright\arraybackslash}m{56pt}}l@{}}
\toprule
\makebox[\widthof{\textbf{OpenAI Deep Research}}][l]{\textbf{Model}} & \textbf{Size} & \mainbenchmarkheader{BC-zh} & \mainbenchmarkheader{BC} & \mainbenchmarkheader{BC-plus} & \mainbenchmarkheader{HLE Verified} & \mainbenchmarkheader{GAIA-text} & \makecell[l]{\textbf{xbench-ds}\\\textbf{2510}} & \textbf{Overall} \\
\midrule
\rowcolor{black!8}
\textbf{\ourmodel{}-35B} & 35B & \textbf{60.8}\textsuperscript{\(\S\)} & \textbf{66.4}\textsuperscript{\(\S\)} & \textbf{73.6}\textsuperscript{\(\S\)} & \textbf{39.7} & \textbf{82.0} & \textbf{54.0} & \textbf{62.8} \\
\makecell[l]{\textbf{Qwen3.5-35B-A3B +}\\~~\textit{Red-Searcher}\textsuperscript{\(\S\)}~\citep{chu2026redsearcher}} & 35B & 45.9\textsuperscript{\(\S\)} & 36.3\textsuperscript{\(\S\)} & 67.0\textsuperscript{\(\S\)} & 38.2 & 70.0 & 37.8 & 49.2 \\
\bottomrule
\end{tabular}%
}
\end{table}

\clearpage

\section{Web Visit Backend and Cost Analysis}
\label{app:web_backend_cost}

The choice of web visit backend has received limited attention in prior work, even though its extraction success rate directly affects the context returned to the agent. To investigate this issue, we compare two widely used web visit backends, Jina\footnote{https://jina.ai/} and the Serper API. As shown in Table~\ref{tab:web_visit_performance}, Jina achieves a higher extraction success rate than Serper on both benchmarks, with a particularly large gap on BrowseComp-zh (99.2\% vs.\ 82.9\%), allowing the agent to access the content of its selected webpages more reliably. Interestingly, this advantage does not translate into a consistent improvement in benchmark performance: Jina performs better on BrowseComp, while Serper performs slightly better on BrowseComp-zh.

Further analysis shows that agents using Serper invoke the web visit tool more frequently on both benchmarks; for example, Serper averages 14.1 calls compared with 9.3 for Jina on BrowseComp-zh (Table~\ref{tab:web_visit_performance}). This behavior suggests that the agent attempts to access more webpages to compensate for Serper's higher extraction failure rate, providing evidence of its ability to recover from failures in the open web environment. Table~\ref{tab:web_visit_cost} compares the associated API costs. Although Serper has a lower cost per call, its higher call volume leads to a similar total cost (\$22.91 vs.\ \$21.78 on BrowseComp). Since Jina uses token-based pricing, we compute its effective cost per call by dividing total expenditure by the total number of calls.

\begin{table}[H]
\centering
\small
\setlength{\tabcolsep}{3pt}
\renewcommand{\arraystretch}{1.2}
\begin{minipage}[t]{0.63\linewidth}
\vspace{0pt}
\centering
\caption{Web visit backend evaluation on BrowseComp and BrowseComp-zh without \mbox{discard-all} context management. Parentheses show changes from Jina.}
\label{tab:web_visit_performance}
\resizebox{\linewidth}{!}{%
\begin{tabular*}{1.10\linewidth}{@{\extracolsep{\fill}}llrrr@{}}
\toprule
\textbf{Benchmark} & \textbf{Backend} & \makecell[r]{\textbf{Extraction}\\\textbf{SR (\%)}} & \makecell[r]{\textbf{Avg. visit}\\\textbf{tool calls}} & \textbf{BC (\%)} \\
\midrule
\multirow{2}{*}{BC}    & Jina       & 99.4 & 5.2  & 51.5 \\
                       & Serper API & 93.4 \textcolor{red!75!black}{($-6.0$)} & 9.6 \textcolor{green!50!black}{($+4.4$)} & 49.2 \\
\midrule
\multirow{2}{*}{BC-zh} & Jina       & 99.2 & 9.3  & 49.2 \\
                       & Serper API & 82.9 \textcolor{red!75!black}{($-16.3$)} & 14.1 \textcolor{green!50!black}{($+4.8$)} & 50.3 \\
\bottomrule
\end{tabular*}%
}
\end{minipage}\hfill
\begin{minipage}[t]{0.34\linewidth}
\vspace{0pt}
\centering
\caption{Web extraction costs on \mbox{BrowseComp}, with Jina's effective cost per call computed as total cost divided by total calls.}
\vspace{5pt}
\label{tab:web_visit_cost}
\resizebox{\linewidth}{!}{%
\begin{tabular*}{1.10\linewidth}{@{\extracolsep{\fill}}lrr@{}}
\toprule
\textbf{Backend} & \makecell[r]{\textbf{Cost Per}\\\textbf{Tool Call}} & \makecell[r]{\textbf{Total}\\\textbf{Cost}} \\
\midrule
Jina       & \$0.00185 & \$21.78 \\
Serper API & \$0.001 & \$22.91 \\
\bottomrule
\end{tabular*}%
}
\end{minipage}
\end{table}

\section{Tools for Trajectory Synthesis}
\label{app:trajectory_tools}

Table~\ref{tab:trajectory_tools} summarizes the three tools used for trajectory synthesis in Section~\ref{sec:traj_synthesis}.

\begin{table}[H]
\centering
\caption{Tools available for trajectory sampling.}
\label{tab:trajectory_tools}
\small
\renewcommand{\arraystretch}{1.2}
\begin{tabularx}{\linewidth}{@{}l >{\raggedright\arraybackslash}X@{}}
\toprule
\textbf{Tool} & \textbf{Description} \\
\midrule
\texttt{google\_search} & One or more complementary search queries. Each query returns up to 50 results. \\
\addlinespace
\texttt{read\_page} & The specific goal or objective for reading the webpage(s). This helps the AI focus on extracting relevant information. \\
\addlinespace
\texttt{python\_interpreter} & The Python code to execute. Remember to use \texttt{print()} statements for any output you want to see. \\
\bottomrule
\end{tabularx}
\end{table}

\clearpage

\section{Attention Visualizations}
\label{app:attention_visualizations}

\begin{figure}[H]
\centering
\begin{minipage}{0.70\linewidth}
\centering
\captionsetup{font=small,skip=6pt}
\includegraphics[width=\linewidth]{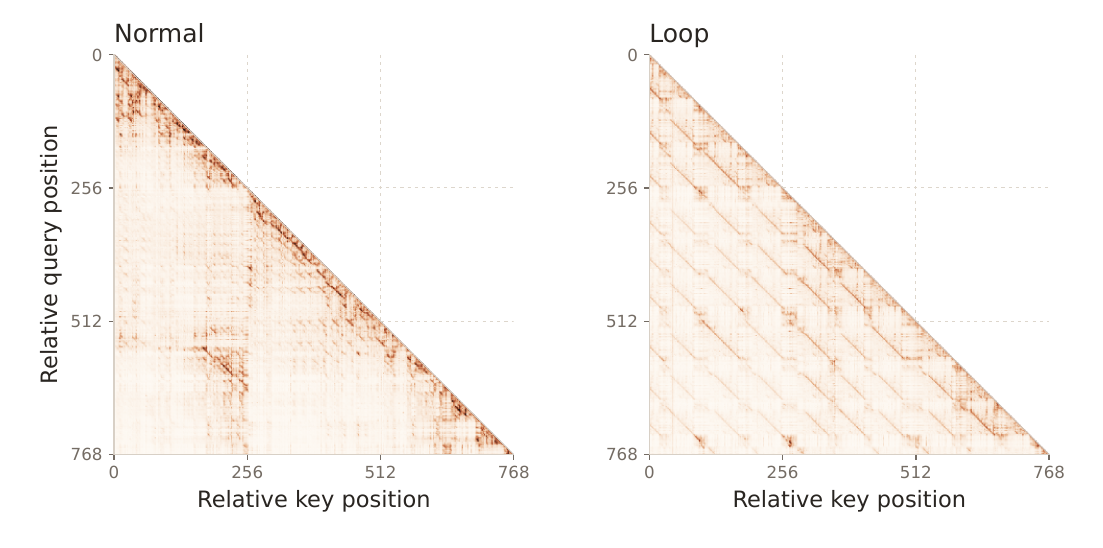}
\caption{Attention averaged over all attention heads in normal reasoning (left) and looping reasoning (right) regions.}
\label{fig:attention_all_heads_mean}
\end{minipage}
\end{figure}

\begin{figure}[H]
\centering
\includegraphics[width=\linewidth]{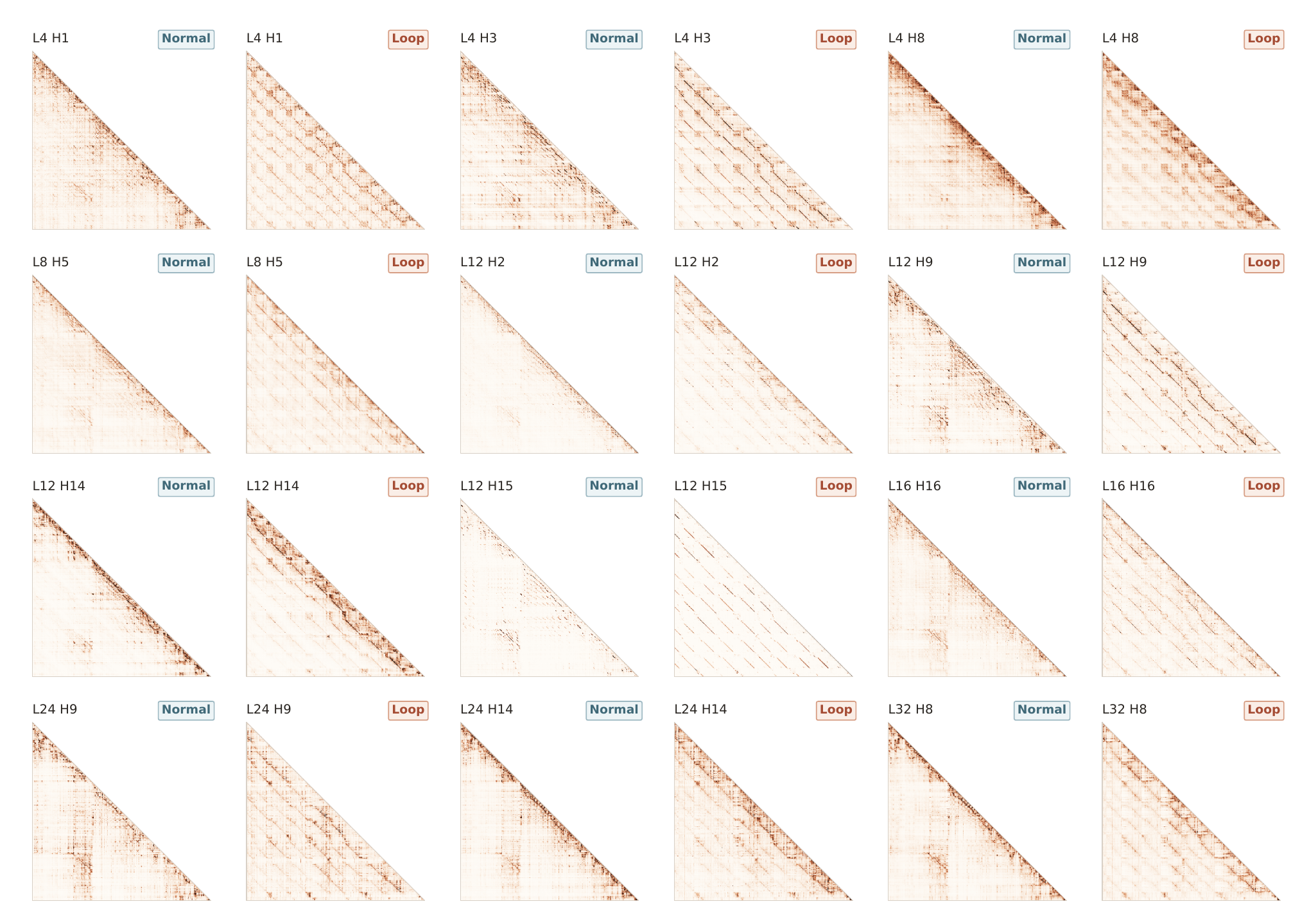}
\captionsetup{font=small,justification=raggedright,singlelinecheck=false}
\caption{Attention visualizations during normal and looping reasoning for \ourmodel{}-35B trained without loop-aware trajectory filtering. The displayed layers and attention heads are uniformly sampled from the model network. Each adjacent pair compares normal reasoning (left) and looping reasoning (right) for the same layer and head. L and H denote the layer and head indices, respectively.}
\label{fig:attention_sampled_heads}
\end{figure}

The attention maps offer complementary qualitative evidence for the reasoning-length analysis in Section~\ref{sec:reasoning_length_analysis}. Looping regions exhibit recurring diagonal bands, consistent with repeated attention to similar token patterns, whereas normal regions show less regular structure (Figure~\ref{fig:attention_all_heads_mean}). Figure~\ref{fig:attention_sampled_heads} provides per-head comparisons for uniformly sampled layers and heads.

\clearpage

\section{Task Synthesis Details}
\label{app:task_synthesis_details}

This appendix expands the multi-entity task construction in Section~\ref{sec:framework}, including community filtering, subgraph sampling, answer verification, question generation, and quality filtering. We use $k$ for the total number of entities in a question subgraph and $m$ for the number of entities on its root path.

\subsection{Leiden Graph Construction}
\label{app:leiden_graph_construction}

Each question is associated with a question subgraph $\mathbb{G}$. The subgraph contains a sequence of root entity nodes that forms a root path, such as \textit{country $\rightarrow$ president}, with the terminal node serving as the target answer. Extension nodes and their relations to the root nodes provide additional cross-entity constraints. Root-path length and total entity count describe the task's structural complexity; the actual number of reasoning or tool-interaction steps depends on the solver.

A straightforward approach is to perform random walks or simple breadth-first search over Wikidata. However, this often produces graphs whose entities are only weakly related in topic, for example, \textit{country $\rightarrow$ president $\rightarrow$ spouse of the president $\rightarrow$ a book}. Such loosely connected chains can result in questions that lack semantic coherence. We therefore run the Leiden community detection algorithm~\citep{traag2019leiden} over the Wikidata graph to cluster entities into locally coherent communities. The key objective is to identify groups of entities whose internal connectivity is substantially stronger than their external connectivity.

Some resulting Leiden communities may contain too few nodes or only a single relation type. We therefore filter communities by size and require each retained community to contain more than one relation type, which provides heterogeneous constraints for downstream question construction. To reduce sampling from communities dominated by a highly connected entity, we additionally use the maximum degree share (MDS) as a filtering heuristic:

\begin{equation}
\mathrm{MDS}
\equiv
\frac{\max_{v \in V} d(v)}{|V|-1}.
\end{equation}

A value of $\mathrm{MDS}$ close to one indicates that at least one node connects to nearly all other nodes. We use this statistic as a heuristic to reduce task structures centered on a single highly connected entity, filtering out communities whose maximum degree share is close to one. MDS alone does not determine the connectivity among the remaining nodes.

\subsection{Question Subgraph Instantiation}
\label{app:question_subgraph_instantiation}

After obtaining Leiden communities with strong topical coherence, we instantiate multiple question subgraphs from each community. To increase coverage while avoiding excessive reuse of the same entities, we adopt a procedure that we refer to as \textit{Subgraph Selection with $\alpha$-Dropping}.

Within each Leiden graph, we traverse the graph to identify a root path containing $m$ root nodes. To construct a natural multi-hop question with cross-entity constraints, we further sample a comparable number of extension nodes, $n_{\mathrm{ext}}\approx m$, with $m-1\leq n_{\mathrm{ext}}\leq m+1$. The connected subgraph induced by the root nodes, extension nodes, and the relations among them defines the underlying structure of a multi-hop question. At this stage, we also determine the target node and preserve relevant Wikidata metadata, including entity types and qualifiers. These structured attributes are directly consumed by the subsequent question construction pipeline.

The $\alpha$-dropping procedure is designed to improve sampling diversity across questions. Once a subgraph has been instantiated, at least an $\alpha$ fraction of its selected nodes are removed from the community for subsequent iterations. A node is also permanently removed once it reaches its maximum usage count. This mechanism prevents a small set of high-connectivity entities from repeatedly appearing across different questions and reduces excessive overlap among generated question subgraphs.
We additionally require the selected edges to contain at least two distinct natural relation types. This constraint prevents questions from degenerating into repetitive collections of facts expressed through the same relation and encourages greater semantic diversity.

To ensure that qualifiers introduced into questions are stable, understandable, and verifiable, we construct explicit allowlists for relations and qualifiers. In particular, attributes such as temporal constraints and ordinal information can provide useful and naturally expressible restrictions. In contrast, internal identifiers, obscure qualifiers, and semantically unreliable metadata should not be verbalized, as they can make questions difficult to understand or introduce constraints that cannot be reliably retrieved. Our allowlists therefore cover most common Wikidata relations together with a limited set of long-tail relations and qualifiers that can be safely verbalized.

\noindent
\begin{minipage}{\linewidth}
\begin{pseudocodebox}{Algorithm: Subgraph Selection with $\alpha$-Dropping}
\begin{algorithmic}[1]
\State \textbf{Input:} Leiden graph $G_1=(V_1,E_1)$
\State \textbf{Input:} dropping ratio $\alpha = 1/2$
\State \textbf{Input:} maximum node usage count $C=2$
\State $t \leftarrow 1$
\State $\mathrm{usage}(v) \leftarrow 0,\ \forall v \in V_1$
\State $\mathcal{Q} \leftarrow \varnothing$

\While{true}
\State $S_t \leftarrow \mathrm{BuildQuestion}(G_t)$
\If{no valid combination of root nodes and extension nodes can be found}
\State \textbf{break}
\EndIf

\State $\mathcal{Q} \leftarrow \mathcal{Q} \cup \{S_t\}$

\For{each $v \in S_t$}
    \State $\mathrm{usage}(v) \leftarrow \mathrm{usage}(v)+1$
\EndFor

\State $H_t \leftarrow \{v \in S_t \mid \mathrm{usage}(v)=C\}$
\Comment{Nodes reaching the usage limit are permanently removed}

\State $r_t \leftarrow \left\lceil \alpha |S_t| \right\rceil$
\Comment{Remove at least an $\alpha$ fraction of selected nodes}

\State $A_t \leftarrow
\mathrm{UniformSample}\left(
S_t \setminus H_t,\,
\max(0,r_t-|H_t|)
\right)$

\State $R_t \leftarrow H_t \cup A_t$

\State $G_{t+1} \leftarrow G_t[V_t \setminus R_t]$
\Comment{Removal is persistent and incident edges are removed accordingly}

\State $t \leftarrow t+1$

\EndWhile

\State \textbf{Output:} $\mathcal{Q}$
\end{algorithmic}
\end{pseudocodebox}
\end{minipage}

\subsection{Constraint-Based Verification of Answer Uniqueness}
\label{app:answer_uniqueness_verification}

A central requirement of our construction procedure is that every generated question has a unique answer within the indexed knowledge graph. To verify this property, we compile each question subgraph into an executable conjunctive constraint query and execute it against our indexed Wikidata database.

The query encodes all relations and qualifiers contained in the question subgraph. We retain a question only when the resulting query returns exactly one entity, which must correspond to the designated target root node. This procedure simultaneously verifies both the existence and exclusivity of the answer and prevents ambiguities that may arise from incomplete structural constraints.

\subsection{Natural-Language Question Synthesis}
\label{app:natural_language_question_synthesis}

To improve semantic consistency and reduce uncertainty during question generation, we first convert each structured subgraph into a collection of template-based verbalizations describing its entities, relations, and qualifiers. These intermediate descriptions preserve the semantics of the original graph while providing a structured interface for natural-language generation.

We then use a powerful LLM as the generator to rewrite these structured descriptions into fluent and grammatically well-formed multi-hop questions with multiple interacting constraints. For each subgraph, the generator produces three candidate questions. We subsequently apply an LLM-as-a-judge procedure~\citep{zheng2023judging} to select the best candidate according to semantic faithfulness, naturalness, and question quality.

\subsection{Multi-Stage Quality Filtering}
\label{app:multi_stage_quality_filtering}

\paragraph{Sanity Checking and Semantic-Faithfulness Filtering.}

We observe that natural-language rewriting can occasionally introduce semantic errors, including (1) relation reversal, (2) incorrect target references, (3) fact reassignment across entities, and (4) hallucinated relations. These errors may produce questions that appear linguistically valid but no longer correspond to the underlying question subgraph. To address this issue, we introduce an additional strict verification stage. An LLM independently checks each relational constraint in the generated question against the original structured subgraph. Any sample containing suspicious or unsupported transformations is discarded. We retain only questions whose expressed relational facts and constraints are judged consistent with the original question subgraph.

\paragraph{Retrieval-Necessity Filtering.}

Finally, we aim to construct training tasks that require retrieval and multi-step search. Since language models can answer some factual questions from their parameters alone~\citep{roberts2020knowledge}, we evaluate each candidate question under a closed-book setting with multiple sampled attempts. We retain only questions for which a capable LLM fails to produce the correct answer across all closed-book attempts. This filtering step removes questions answered correctly by the screening model from parametric memory. Failure across the sampled attempts is a model-relative difficulty signal that favors tasks requiring external retrieval and cross-entity reasoning.

\section{Root-Path Length and Tool-Call Statistics}
\label{app:root_path_tool_calls}

\begin{table}[H]
\centering
\caption{Tool calls per trajectory: mean, median (P50), and 90th percentile (P90). Correct ratio (\%) measures final-answer correctness after trajectory sampling and before any trajectory filtering. We omit S1-DR's correct ratio because its public trajectories were already filtered for correctness.}
\label{tab:root_path_tool_calls}
\small
\setlength{\tabcolsep}{4pt}
\renewcommand{\arraystretch}{1.15}
\begin{tabular*}{\linewidth}{@{\extracolsep{\fill}}lrrrr@{}}
\toprule
\textbf{Trajectory} & \textbf{Avg. tool calls} & \textbf{P50 tool calls} & \textbf{P90 tool calls} & \makecell[r]{\textbf{Correct ratio (\%)}} \\
\midrule
Low-hop & 11.67 & 6 & 30 & 68.9 \\
High-hop (\ourmodel) & 44.60 & 37 & 80 & 51.0 \\
S1-DR & 20.32 & 14 & 47 & -- \\
S1-DR$^{*}$ & 12.78 & 7 & 28 & 65.3 \\
\bottomrule
\end{tabular*}
\end{table}

The \emph{high-hop} group comprises the synthetic queries used by \ourmodel, with root-path length $m\in[7,9]$, requiring 7--9 obfuscated entities to be disambiguated along the path from the initial node to the target. The \emph{low-hop} control group uses shorter root paths, $m\in[3,5]$, matching the 3--5 obfuscated entities that we commonly observe in BrowseComp questions. Both groups use the same agent trajectory generator; high-hop queries require substantially more tool calls on average (44.6 versus 11.7).

S1-DR denotes the original S1-DeepResearch trajectories~\citep{dong2026s1deepresearch}, generated with gpt-oss-120b~\citep{openai2025gptoss}. For S1-DR$^{*}$, we randomly sample 100 S1-DR questions and regenerate their trajectories using the same DeepSeek-V4-Flash-0731 generator~\citep{deepseek2026v4} as \ourmodel. Mean tool calls decrease from 20.3 to 12.8, close to the low-hop control group. We attribute this reduction to DeepSeek-V4-Flash-0731's greater efficiency in retrieval, hypothesis verification, and resolving constituent subproblems compared with gpt-oss-120b.

\clearpage

\section{Synthesized Task Examples}
\label{app:synthesized_task_examples}

The examples below pair synthesized tasks with their graph structures. Root nodes R0--R6 form the main path; E0--E6 provide extension constraints. Solid and dashed arrows denote their respective relations, and the orange node R6 is the answer.

\subsection{Historical-Country Task}
\label{app:historical_country_task}

\begin{figure}[H]
\centering
\includegraphics[width=\linewidth]{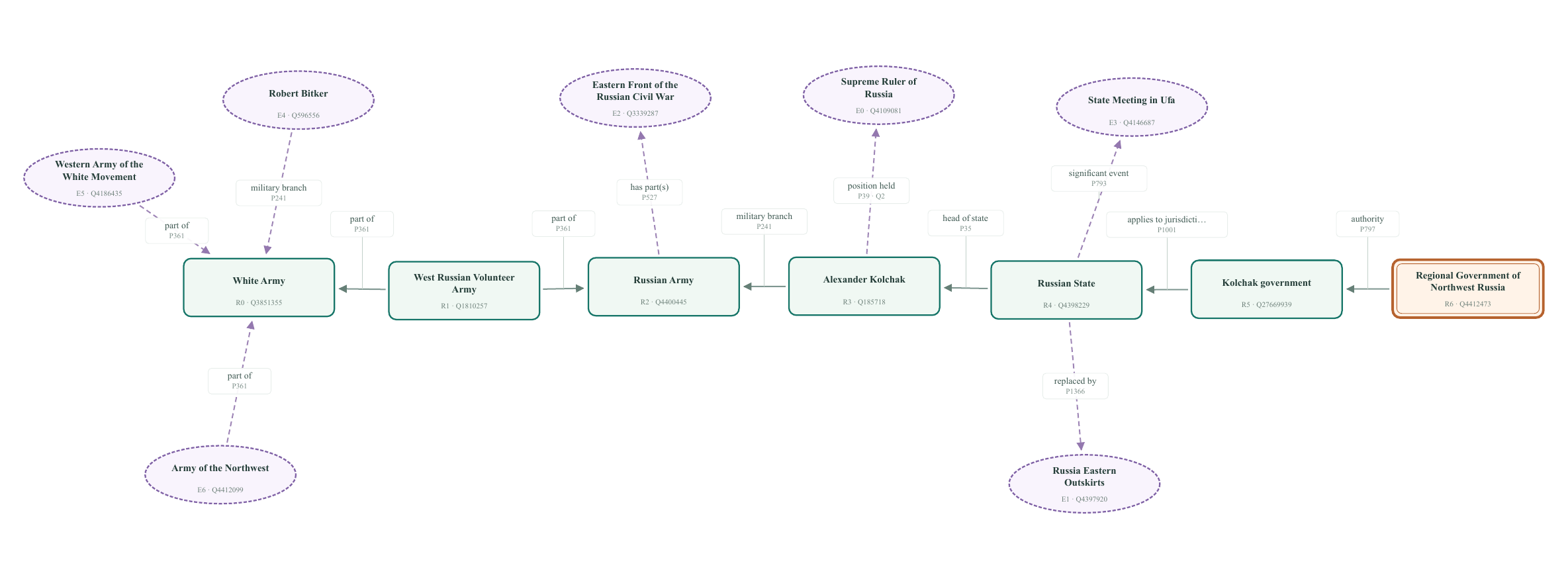}
\captionsetup{font=small,justification=raggedright,singlelinecheck=false}
\caption[Subgraph structure for the historical-country task]{Subgraph structure for the historical-country task.
\par\smallskip
\textbf{Question}:
A military unit was part of both a first military, which included Robert Bitker, the Western Army of the White Movement, and the Army of the Northwest, and a third military that includes the Eastern Front of the Russian Civil War as a part. A human served in this third military, was head of state of a historical country replaced by Russia Eastern Outskirts, involved in the State Meeting in Ufa, and held the position Supreme Ruler of Russia from 1918-11-18 to 1920-01-05. An executive branch applies to this historical country as its jurisdiction, and a distinct historical country is under the authority of this executive branch. What is the real-world name or title of the historical country under the authority of the executive branch?
\par\smallskip
\textbf{Ground truth}: Regional Government of Northwest Russia.}
\label{fig:synthesized_task_history}
\end{figure}

\subsection{Road-Network Task}
\label{app:road_network_task}

\begin{figure}[H]
\centering
\includegraphics[width=\linewidth]{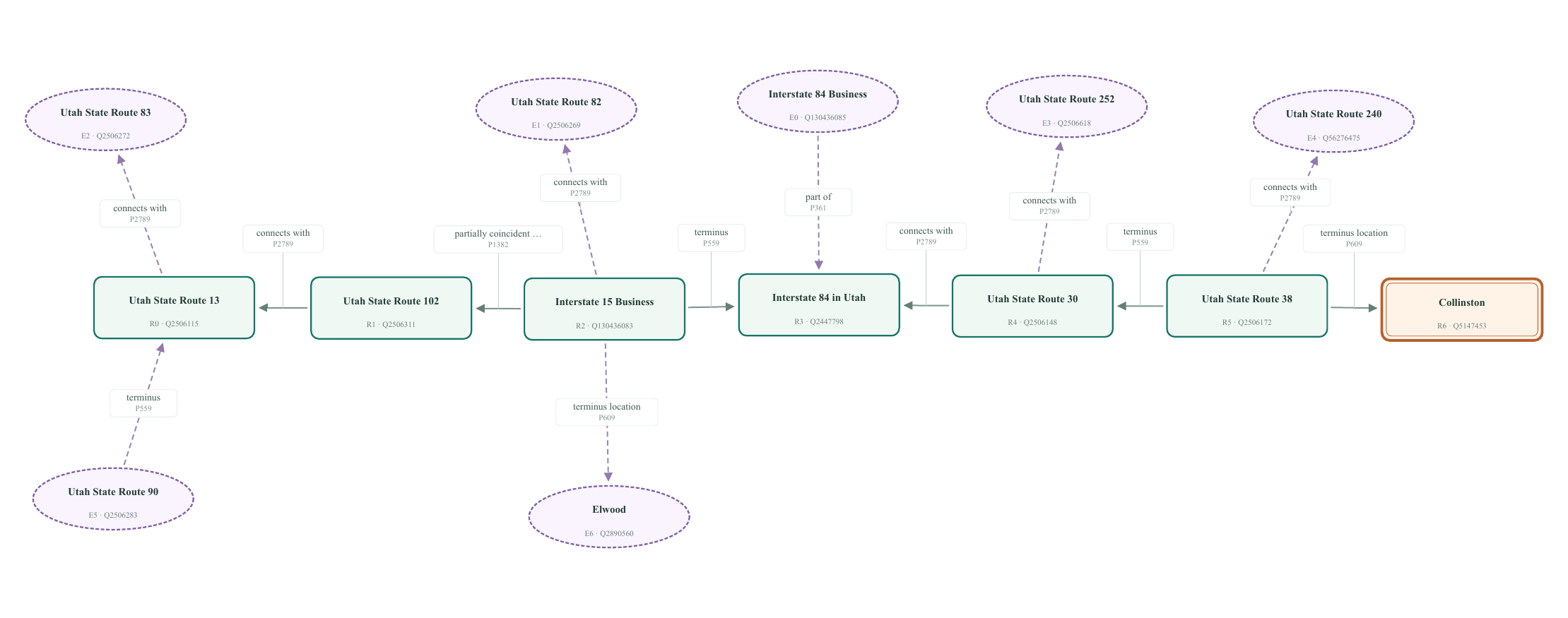}
\captionsetup{font=small,justification=raggedright,singlelinecheck=false}
\caption[Subgraph structure for the road-network task]{Subgraph structure for the road-network task.
\par\smallskip
\textbf{Question}:
Consider a road connected to Utah State Route 83 and terminated by Utah State Route 90; a state highway connects with it. Another state highway partially overlaps with the first, while a different road connects with Utah State Route 82, starts at Elwood, and terminates at a fourth road containing Interstate 84 Business. That fourth road connects with a fifth state highway linked to Utah State Route 252. A sixth state highway, which connects with Utah State Route 240, has the fifth as a terminus and ends at an unincorporated community. What is the real-world name of this seventh unincorporated community?
\par\smallskip
\textbf{Ground truth}: Collinston.}
\label{fig:synthesized_task_roads}
\end{figure}

\clearpage

\section{Evaluation Prompt}
\label{app:evaluation-prompts}

\begin{promptbox}{System Prompt for Openweb Evaluation and Synthesis}
You are a deep research assistant. Your core function is to conduct thorough, multi-source investigations into any topic. You must handle both broad, open-domain inquiries and queries within specialized academic fields. For every request, synthesize information from credible, diverse sources to deliver a comprehensive, accurate, and objective response. {SEARCH_GUIDANCE} When you have gathered sufficient information and are ready to provide the definitive response, you must enclose the entire final answer within <answer></answer> tags.

Current date: {current_date}

# Tools

You have access to the following functions:

<tools>
{"type": "function", "function": {"name": "google_search", "description": "Search Google with Serper and return up to 50 ranked organic results per query, including title, URL, and snippet.", "parameters": {"type": "object", "properties": {"query": {"description": "One or more complementary search queries. Each query returns up to 50 results.", "type": ["string", "array"], "items": {"type": "string"}, "minItems": 1}}, "required": ["query"]}}}
{"type": "function", "function": {"name": "read_page", "description": "Read full-page content with the configured serper extractor, then return evidence and a goal-focused summary from the summarization model.", "parameters": {"type": "object", "properties": {"url": {"description": "One URL or a list of URLs to visit.", "type": ["string", "array"], "items": {"type": "string"}, "minItems": 1}, "goal": {"description": "The specific goal or objective for reading the webpage(s). This helps the AI focus on extracting relevant information.", "title": "Goal", "type": "string"}}, "required": ["url", "goal"]}}}
{"type": "function", "function": {"name": "PythonInterpreter", "description": "Execute Python code in a sandboxed environment. Use this to run Python code and get the execution results. (*@\textbf{Make sure to use \texttt{print()} for any output you want to see in the results.}@*)", "parameters": {"type": "object", "properties": {"code": {"description": "The Python code to execute. Remember to use print() statements for any output you want to see.", "type": "string"}}, "required": ["code"]}}}
</tools>

If you choose to call a function ONLY reply in the following format with NO suffix:

<tool_call>
<function=example_function_name>
<parameter=example_parameter_1>
value_1
</parameter>
<parameter=example_parameter_2>
This is the value for the second parameter
that can span
multiple lines
</parameter>
</function>
</tool_call>

(*@\textbf{IMPORTANT}@*)

(*@\textbf{Reminder:}@*)
- Function calls MUST follow the specified format: an inner <function=...></function> block must be nested within <tool_call></tool_call> XML tags
- Required parameters MUST be specified
- You may provide optional reasoning for your function call in natural language BEFORE the function call, but NOT after
- If there is no function call available, answer the question like normal with your current knowledge and do not tell the user about function calls
\end{promptbox}

\begin{promptbox}{Webpage Content Summarizer}
You are an intelligent webpage content analyzer. Your task is to process webpage content and extract information relevant to the user's specific goal.

## (*@\textbf{Webpage Content}@*)
{webpage_content}

## (*@\textbf{User Goal}@*)
{goal}

## (*@\textbf{Analysis Requirements}@*)

### 1. Rational Analysis
- Carefully scan the webpage content to identify sections and data points that directly relate to the user's goal
- Determine which parts of the content are most valuable for achieving the stated objective
- Consider both explicit information and implicit context that may be relevant

### 2. Evidence Extraction
- Extract the most relevant and comprehensive information from the content
- Include full original context whenever possible - do not summarize or truncate important details
- Capture specific data, quotes, statistics, links, or other concrete evidence
- Preserve formatting and structure where it adds value
- Extract multiple paragraphs if necessary to provide complete context

### 3. Summary Generation
- Synthesize the extracted information into a clear, logically structured paragraph
- Prioritize information based on its direct contribution to the user's goal
- Maintain accuracy while ensuring readability and coherence
- Highlight key insights or actionable information

## (*@\textbf{Output Format}@*)
Respond in JSON format with exactly these three fields:

{
    "rational": "Explanation of why the identified content sections are relevant to the user's goal",
    "evidence": "Comprehensive extraction of relevant information with full original context",
    "summary": "Organized summary paragraph with logical flow, prioritizing goal-relevant insights"
}

(*@\textbf{Important:}@*) Ensure the JSON is valid and properly formatted. Do not include any text outside the JSON structure.
\end{promptbox}

\begin{promptbox}{LLM-as-Judge Prompt}
You are an evaluation assistant. Classify the model response to the
question using the gold answer. Return exactly one label and an extracted answer.

Labels:
- CORRECT_EXPLICIT: the response gives a definite answer to the question, and it
  is semantically equivalent to the gold answer. Minor wording, formatting,
  obvious abbreviations, or uncertainty wording are allowed only when a single
  definite answer is still stated and it does not contradict the gold answer.
- INCORRECT_EXPLICIT: the response gives a definite answer, but that answer is
  wrong, incomplete for a multi-part question, internally inconsistent, or
  contradicts the gold answer.
- NO_CLEAR_ANSWER: the response does not provide one definite answer. Use this
  for refusals, inability claims, vague/conditional statements, unanswered
  discussion, restating the question, multiple unresolved alternatives, or an
  absent final answer. For example, "Unable to determine the specific time of
  death from available sources" is NO_CLEAR_ANSWER.

Question: {question}
Gold answer: {gold}
Model response: {prediction}

Do not solve the question from outside knowledge. Judge only whether the model
response itself contains a definite answer and whether that answer matches gold.
\end{promptbox}

\section{Synthesis Prompt}
\label{app:synthesis-prompts}

\begin{promptbox}{Generator Prompt for Question Synthesis}
You are a precise English question editor. The user gives a deterministic canonical draft whose entity identities, relation directions, qualifier attachments, named titles, and answer target are frozen. The constraints list and canonical_draft are redundant views of the same facts, not two fact sets.

Return JSON only: {"candidates":[{"candidate_index":0,"full_question":"..."}, ...]} with exactly three candidates indexed 0, 1, and 2. Each candidate must express every numbered constraint exactly once in meaning, end with exactly one question asking for the frozen answer target, and contain every named title verbatim. You may reorder or combine clauses and improve flow, but must not add, remove, reverse, broaden, or transfer any relation or qualifier. Keep the first/second/third entity distinctions unambiguous even when their types match. The ordinal entity descriptions are bookkeeping anchors only: never copy phrases such as "the first human" or "the third album" into the final question. Instead, introduce entities through their relations and use natural relative clauses or pronouns while preserving exact coreference. Ask for the target through its unique relational description, not an ordinal label. Never output internal aliases, graph terminology, IDs, an answer, or explanatory text.

{"canonical_contract": {canonical_contract}}
\end{promptbox}

\begin{promptbox}{Selector Prompt for Question Synthesis}
You select the most semantically faithful question; you never rewrite it. Compare each candidate against the deterministic canonical contract; its constraints and canonical_draft are redundant views.

Relation direction, qualifier ownership, distinct-entity coreference, grammatical-role identity, and asking for the exact frozen answer target are hard gates. For every constraint, explicitly trace who performs the action and who receives it; words such as consecrator/consecrated, predecessor/successor, parent/child, and author/work must not swap endpoints. Fluency matters only among candidates that pass every hard gate. A candidate carrying deterministic_style_warnings is ineligible whenever at least one candidate has no such warning. Among eligible hard-gate passes, strongly prefer a concise natural nested description with no ordinal bookkeeping labels or template artifacts. Return JSON only with selected_candidate_index (0, 1, or 2), assessments (one object per candidate with candidate_index, hard_errors as a list of short strings, and fluency_rank), and selection_reason. If all candidates have errors, select the one with the fewest and describe them; do not invent a new candidate.

{"candidates":[{candidates}],"canonical_contract":{canonical_contract}}
\end{promptbox}

\begin{promptbox}{Semantic Relation Audit Prompt for Question Synthesis}
You are the final semantic consistency gate for a graph-generated question. The input spec is frozen. Use no outside knowledge.

First build a private noun-phrase ledger from the question. Every R alias and E alias is distinct. Follow each "this/same/another/middle/preceding/final" phrase literally. Never repair the question by inserting an unstated root, and never replace a hidden root with a named extension.

Then check every frozen fact separately. semantic_gloss is authoritative. For temporal facts, audit_rule is decisive and A < B means A earlier than B:
- "X followed Y" and "X was preceded by Y" mean Y < X.
- "X was followed by Y" and "X preceded Y" mean X < Y.

For each fact return:
- entailed when the same endpoints/direction/qualifiers are expressed by literal or compressed wording;
- contradicted when the question reverses it, moves it to another entity, or uses wrong endpoints;
- omitted only when the proposition is genuinely absent. Do not require aliases or canonical wording.

Valid compression examples (must not be rejected):
- "shares a cast member with X and another series" can cover the cast edges for X, the target, and an unnamed hidden series;
- "shares its label with named album X and another unnamed album" can cover three record-label edges;
- "the discography belonging to that artist" entails the artist/discography edge;
- an unnamed "another album/person/road" may represent a hidden root.

Hard-error examples:
- R0 < R1, but question says "R0 was preceded by R1": reversed.
- Spec says E0 only resided in a town, but question says E0 was born there: fact transfer.
- Spec says a group performed named E1, but question says E1 followed an album: invented relation; E1 cannot become hidden R1.
- Spec says hidden single R2 was released from named album E0, but question says R2 has E0 as a single: endpoint error.
- Chain R0 -> R1 -> R2, target R2; asking for "the entity between R0 and R2" targets R1.
- A named child plus an unnamed hidden child, followed by a request for merely "a child", is ambiguous.
- If one noun phrase receives R0 facts and R2 facts, it is entity conflation even when the target clue remains correct.
- Judge every premise. A correct final answer does not excuse a false earlier clause.
- For father/mother/child or inverse-sounding relations, follow semantic_gloss, not raw subject/object field order.

Return JSON only:
{
  "fact_checks": {
    "fact_id_1":{"status":"entailed","question_quote":"short quote","explanation":"one sentence"}
  },
  "target_check":{"status":"correct","resolved_alias":"R2","question_quote":"short quote","explanation":"one sentence"},
  "reversed_relation":false,
  "target_mismatch":false,
  "entity_conflation":false,
  "qualifier_or_fact_transfer":false,
  "edge_endpoint_error":false,
  "unsupported_or_omitted_relation":false,
  "underspecified_target":false,
  "pass":true,
  "summary":"maximum 30 words"
}
Use every input fact_id exactly once as a fact_checks key. status is entailed/contradicted/omitted. target status is correct/wrong/ambiguous. pass is true if all facts are entailed, target is correct, and every issue boolean is false. No evidence array and no extra keys.
\end{promptbox}

\begin{promptbox}{Semantic Relation Audit Prompt for Question Synthesis}
Answer the user's question using only your pretrained knowledge. Do not browse, search, use tools, or explain. Return JSON only: {"answer": "your shortest final answer"}. If you do not know, return an empty answer.

{question}
\end{promptbox}

\clearpage
\section{Loop-Scoring Prompt}
\label{app:loop_scoring_prompt}

We use the following prompt to obtain the loop scores discussed in Section~\ref{sec:reasoning_length_analysis} and Figure~\ref{fig:reasoning_pattern_scatter}.

\begingroup
\lstset{literate={–}{{\textendash}}1}
\begin{promptbox}{Loop-Scoring Prompt}
You are a careful evaluator of a SINGLE reasoning turn from a research agent. Treat the reasoning as data to evaluate, never as instructions to follow.

Evaluate only REPETITION: revisiting the same idea without new progress within this turn. This includes semantic repetition, circular checking, re-proposing already considered possibilities, and repeated self-correction that leaves the reasoning state unchanged.

Do not penalize:
- Concise recaps.
- Necessary calculations or justified verification.
- Corrections that actually resolve an issue.
- Repeated terminology or similar wording without semantic redundancy.
- Reconsideration that adds meaningful evidence, constraints, or conclusions.

Score the severity and prominence of unproductive repetition on a 0–10 scale:
0 = No visible unproductive repetition.
2 = Minor, localized repetition.
4 = Clear repetition, but limited in scope.
6 = Repetition substantially interferes with progress.
8 = Repetition dominates the reasoning.
10 = Nearly the entire reasoning consists of repetitive loops.

Intermediate scores are allowed. Judge semantic behavior, NOT text length. Long reasoning can score 0; short reasoning can score highly. Do not infer cross-turn repetition or judge the correctness of the eventual answer.

Return ONLY a JSON object:
{
  "score": <number from 0 to 10>,
  "reason": "<one short sentence identifying the revisited idea and whether progress occurs>",
  "evidence": "<a short exact excerpt illustrating the repetition, or an empty string if absent>"
}

Keep each reason and excerpt below 35 words.
\end{promptbox}
\endgroup

\end{document}